\documentclass[letterpaper]{article} 
\usepackage{aaai2027}  
\usepackage[hyphens]{url}  
\usepackage{graphicx} 
\usepackage{natbib}  
\usepackage{caption} 
\usepackage{float}
\usepackage{booktabs}
\usepackage{multirow}
\usepackage{algorithmic}
\usepackage{fontawesome5}
\usepackage{xspace}
\usepackage{amsmath}
\usepackage{subcaption}
\usepackage{placeins}
\usepackage{nicefrac}
\usepackage{xfrac}
\usepackage{paralist}
\usepackage{upgreek}
\usepackage{bm}
\usepackage{amssymb}
\usepackage[ruled,linesnumbered]{algorithm2e}
\usepackage{xcolor}
\usepackage{colortbl}

\newcommand{\sys}{\textsc{Parrot}\xspace}

\newcommand{\imagenetSymb}{\faCameraRetro\xspace}
\newcommand{\qqpSymb}{\faQuora\xspace}

\newcommand{\mbppSymb}{\faTerminal\xspace}
\newcommand{\tsignSymb}{\faMapSigns\xspace}

\title{\sys: Pareto-Guided Search for Compositional
Perturbation Testing of Deep Learning Systems}

\author{Arooj Arif\textsuperscript{1}, Tobias Hartung\textsuperscript{1}, Elena Botoeva\textsuperscript{2}, Alexandros Koliousis\textsuperscript{1}}
\affiliations{%
  \textsuperscript{1}Northeastern University London, London, United Kingdom\\
  \textsuperscript{2}University of Kent, Canterbury, United Kingdom\\
  a.arif@northeastern.edu, t.hartung@northeastern.edu, e.botoeva@kent.ac.uk, a.koliousis@northeastern.edu
}

\begin{document}

\maketitle

\begin{abstract}
Deep learning models remain vulnerable to input
perturbations, particularly when multiple corruptions
co-occur. Compositional robustness testing poses two
challenges: the combinatorial growth of the perturbation
space and identifying configurations that expose model
weaknesses without severely distorting the inputs.
We present \sys, a Pareto-guided framework for
configuration-level compositional robustness testing.
\sys formulates testing as bi-objective optimisation,
jointly maximising performance degradation and input
fidelity, measured using modality-specific metrics.
Using NSGA-II as its default optimiser, \sys
approximates the global Pareto front of a discrete
multi-perturbation space.
Across four benchmarks spanning vision, natural
language, and code generation, with two fidelity
metrics per benchmark (SSIM and KID for vision;
chrF and BERT-F1 for language and code), \sys
achieves mean final Pareto front recall (Coverage)
of 98--100\% and mean penalised recovery costs
(Space) of 49--78\% of the configuration space,
reported as rounded means over ten search seeds.
Structural queries further uncover local Pareto fronts,
revealing region-specific trade-offs involving
configurations dominated globally or excluded from
global Pareto analysis, while reusing previous evaluations.
\end{abstract}

%
%
%
%
%

\section{Introduction}
\label{sec:introduction}

Modern deep learning models can remain vulnerable to
small adversarial perturbations despite strong benchmark
performance
~\cite{szegedy2014intriguing,goodfellow2015adversarial}.
This raises a broader question: \emph{how do these
models behave when multiple perturbations are applied
in combination?}
Established perturbation benchmarks, such as ImageNet-C
and MNIST-C, evaluate individual perturbation types
at predefined severity levels~\cite{imagenetc,mu2019mnistc}.
In practice, however, multiple input degradations
can co-occur, as illustrated by adverse weather
combinations in autonomous driving
~\cite{musat2021multiweather}.
Robustness to input perturbations is also important
in applications such as autonomous driving
~\cite{hao2024your} and medical imaging
~\cite{chuah2024towards}.

Previous work has investigated interactions between
input transformations in robustness evaluation and
data augmentation
~\cite{mintun2021interaction,hendrycks2020augmix}.
Compositional robustness testing examines model
behaviour under combinations of perturbation types
and severity levels~\cite{testifai2026}.
Systematically exploring compositional perturbation
spaces poses two challenges:

\begin{inparaenum}[\it (i)]

\item
\emph{Combinatorial growth.}
With $n$ perturbation types and $\ell$ discrete levels
per type, including the inactive level, a fixed
application sequence yields $\ell^n$ configurations.
For example, four perturbation types with six levels
each yield $6^4=1{,}296$ configurations.
Exhaustive evaluation is computationally expensive
because model performance must be measured on the
perturbed test dataset for every configuration.

\item
\emph{Uneven diagnostic value.}
Some configurations substantially reduce model
performance but severely distort the inputs,
whereas others expose model weaknesses while
retaining high input similarity.
Higher perturbation order or severity may not
increase degradation or reduce fidelity.

\end{inparaenum}

We formulate compositional robustness testing as
a bi-objective optimisation problem, jointly
maximising \emph{task-performance degradation}
and \emph{input fidelity} measured across a test
dataset.
The former captures the reduction in model performance,
while the latter quantifies similarity between original
and perturbed inputs.
However, high input fidelity does not guarantee that
the original ground truth remains valid after
perturbation~\cite{riccio2023invalid}.
Rather than imposing a predefined fidelity threshold
or combining the objectives into a single score,
we seek Pareto-optimal configurations for which
neither objective can be improved without worsening
the other~\cite{miettinen1999}.
These configurations represent different trade-offs
between performance degradation and input fidelity.

We introduce \sys, a modular framework that separates
configuration evaluation from the search heuristic,
using NSGA-II~\cite{deb2002fast} as its default
optimiser.
While global search identifies trade-offs across the
entire test space, testers may also be interested in
specific regions.
\sys therefore supports structural queries that
restrict search by perturbation order (i.e., the
number of active perturbation types) or severity
range, while reusing previously evaluated
configurations.
While TestifAI~\cite{testifai2026} estimates model
robustness across perturbation configurations,
\sys identifies configurations that expose model
weaknesses while retaining input fidelity.
By analysing global and local Pareto fronts,
\sys reveals how degradation--fidelity trade-offs
vary across perturbation orders and severity ranges,
including those overlooked globally.
Our contributions are:

\begin{itemize}

\item
A bi-objective formulation of compositional robustness
testing that jointly optimises dataset-level performance
degradation and input fidelity across the test space.

\item A structural-query mechanism for region-specific Pareto analysis across perturbation orders and severity ranges, uncovering local tradeoffs absent from the global front while reusing cached evaluations.

\item
An empirical analysis of degradation--fidelity
trade-offs across four benchmarks using two fidelity
metrics each, and comparison of eight
search methods against exact reference Pareto fronts
in terms of configuration recovery, objective-space
approximation, and evaluation cost.

\end{itemize}

Code is available in an anonymised OSF
repository.\footnote{\url{https://osf.io/htgcq/overview?view_only=6e92fd01b6b34c079b6a20503aa6c699}}

\section{Related Work}
\label{sec:related}

\subsection{Input-Level Testing}
\label{sec:ilt}

Deep learning testing approaches commonly generate or
prioritise individual inputs to expose model weaknesses.
DeepXplore and DeepGauge use neural activation criteria
to guide test generation or assess test coverage
~\cite{deepxplore,ma2018deepgauge}.
DeepGini prioritises inputs based on prediction
uncertainty, while Surprise Adequacy measures the
novelty of model behaviour relative to training data
~\cite{deepgini,kim2019surprise}.
Other approaches target specific properties, such as
discriminatory behaviour through adversarial
sampling~\cite{zhang2020fairness}.
Unlike these approaches, \sys uses perturbation
configurations (e.g., image blurring at severity 2
and brightness adjustment at severity 3), rather than
individual inputs, as the unit of analysis.

\subsection{Perturbation-Level Robustness Testing}
\label{sec:plt}

Perturbation-based robustness testing examines model
behaviour under input transformations (e.g., image
blurring, word substitution, and code formatting changes).
ImageNet-C and MNIST-C evaluate robustness to image
corruptions~\cite{imagenetc,mu2019mnistc}.
In natural language processing, TextAttack supports
adversarial testing (e.g., synonym substitution and
character-level modifications)~\cite{morris2020textattack},
while CheckList assesses model behaviour through
linguistic capabilities and test types
~\cite{ribeiro2020beyond}.
ReCode evaluates robustness to input perturbations
(e.g., variable renaming and code formatting changes) in code generation~\cite{wang2023recode}.

Several studies investigate how perturbation selection
affects robustness evaluation.
Fawzi et al.\ establish theoretical bounds relating
robustness to random perturbations (e.g., random pixel
noise) and adversarial perturbations (e.g., pixel
modifications deliberately chosen to cause
misclassification)~\cite{fawzi2016}.
Rice et al.\ propose a robustness measure that
interpolates between average-case and worst-case
robustness~\cite{rice2021}.
Olivier and Raj investigate the difficulty of finding
adversarial perturbations under directional
constraints~\cite{olivier2023}, while Rossolini examines
whether adversarial robustness reflects robustness to
random noise of the same magnitude~\cite{rossolini2026}.

Performance degradation may be misleading if
perturbations change the expected outputs
~\cite{riccio2023invalid}.
In \sys, performance and fidelity metrics are
selected according to the testing objectives.
They quantify changes in model performance and
input similarity, respectively, but do not guarantee
ground-truth preservation.

\subsection{Compositional Robustness Testing}
\label{sec:clt}

Beyond individual perturbations, combinations of
input transformations have been investigated in
robustness evaluation, combinatorial testing, and
data augmentation~\cite{mintun2021interaction,
chandrasekaran2021combinatorial,hendrycks2020augmix}.
DeepTest and DeepHunter explore transformed inputs
through coverage-guided testing
~\cite{deeptest,xie2019deephunter}, while CIT4DNN
applies combinatorial interaction testing in a
compressed latent space~\cite{dola2024cit4dnn}.
Adversarial robustness studies also consider multiple
perturbation models (e.g., spatial and pixel-level
perturbations)~\cite{engstrom2019,tramer2019,hsiung2023}.

Closely related to \sys is TestifAI~\cite{testifai2026},
which uses partial model tomography to estimate
robustness to higher-order perturbation combinations
from low-order evaluations.
Both frameworks operate over structured compositional
test spaces but address different objectives:
TestifAI estimates model robustness, whereas \sys
searches for perturbation configurations that
represent Pareto-optimal trade-offs between
performance degradation and input fidelity
across a test dataset.

\subsection{Multi-Objective Optimisation in Testing}
\label{sec:moo}

Search-based optimisation has been applied to
whole-test-suite generation~\cite{fraser2013whole}
and many-objective test generation
~\cite{panichella2015reformulating}.
Pareto-based optimisation identifies trade-offs
between competing objectives without aggregating
them into a single fitness function~\cite{miettinen1999}.
In deep learning testing, search-based approaches
generate failure-inducing inputs
~\cite{deepxplore,guo2018dlfuzz}, explore behavioural
boundaries~\cite{riccio2020deepjanus}, and identify
failure-inducing simulation scenarios
~\cite{fahmy2023sede,attaoui2025gan}.

Multi-objective optimisation algorithms employ
different strategies to approximate Pareto fronts.
NSGA-II uses non-dominated sorting and crowding
distance~\cite{deb2002fast}, R-NSGA-II uses reference
points to guide search towards preferred solutions
~\cite{deb2006reference}, and MOEA/D decomposes
multi-objective problems into scalar optimisation
subproblems~\cite{zhang2007moead}.
\sys uses NSGA-II as its default optimiser and
compares it with alternative multi-objective,
scalarisation-based, and random search methods.

Quality-diversity approaches, such as MAP-Elites,
search for high-quality solutions across regions
of a feature space~\cite{mouret2015illuminating}.
DeepHyperion applies this approach to discover
diverse failure-inducing inputs characterised by
interpretable features (e.g., digit boldness and
discontinuity)~\cite{zohdinasab2021deephyperion}.
In contrast, \sys searches for Pareto-optimal
perturbation configurations within regions defined
by perturbation orders or severity ranges.
The contribution of \sys therefore lies in its
testing formulation and global and region-specific
Pareto analysis, rather than in a new optimisation
or caching algorithm.

\begin{figure}[t]
    \centering
    \includegraphics[width=1.0\linewidth]{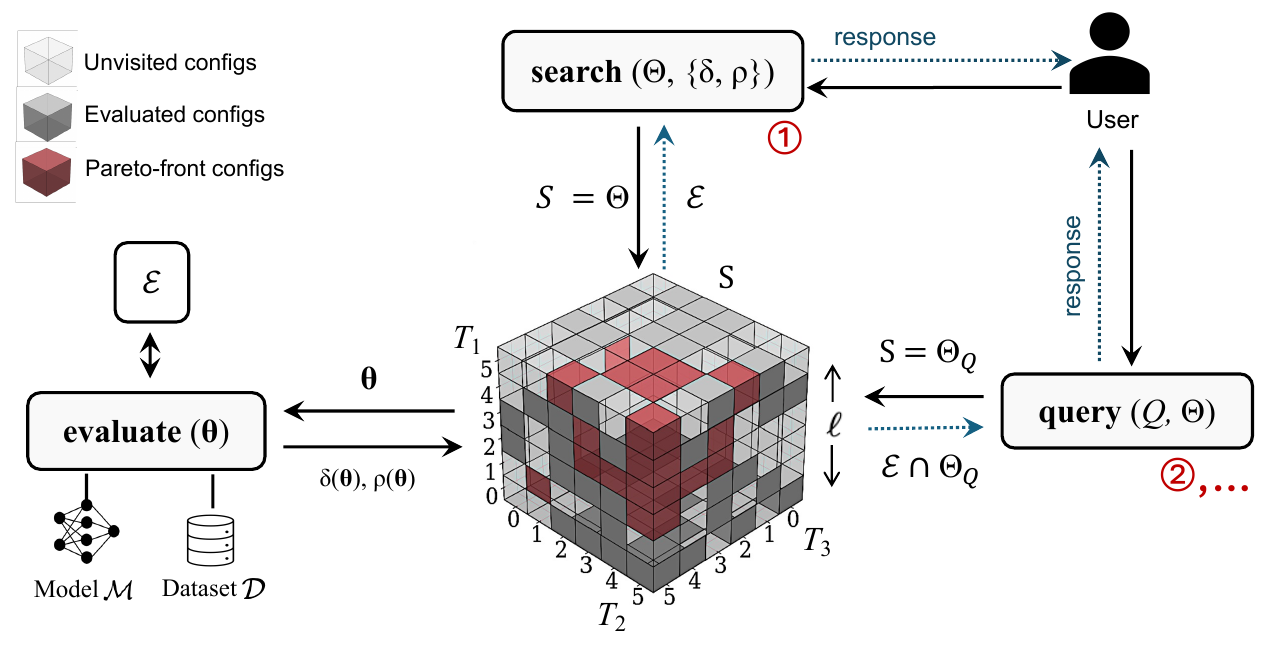}
    \caption{The \sys workflow.}
    \label{fig:model}
\end{figure}

\section{The \sys Framework}
\label{sec:framework}

Exhaustively evaluating all perturbation configurations
can be expensive as the number of perturbation types
and severity levels increases. Rather than evaluating
the entire test space, \sys guides search towards
configurations that reveal potential model weaknesses
under a limited proposal budget.
As shown in Figure~\ref{fig:model}, \sys serves
compositional robustness testing with a simple idea:
\emph{search once, then ask many questions}.
In the \emph{global search} stage, \sys seeks to
approximate the Pareto front of performance
degradation and input fidelity.
This allows testers to identify configurations that
cause substantial performance degradation despite
high input fidelity, as well as configurations
representing other trade-offs between the two
objectives.

The \emph{query stage} enables more focused
investigation of model weaknesses under specific
perturbation conditions.
For example, a tester may ask \emph{``What are the
best trade-offs when only one perturbation type is
applied?''} or \emph{``\dots when exactly three
perturbation types are combined?''}
\sys answers by searching the corresponding region
of the test space, reusing configurations already
evaluated during global search.
Both stages use the same search procedure, allowing
testers to select the search heuristic and proposal
budget according to their testing objectives.
For example, testers may seek to approximate the
entire Pareto front or prioritise particular
trade-offs, such as configurations with high values
for both performance degradation and input fidelity.

\subsection{Perturbation Test Space}
\label{sec:perturbation-space}

We view perturbations as controlled input transformations
(e.g., blur, noise, or whitespace corruption).
Let $\mathcal{D}$ be the clean test dataset and
$\{T_1,\ldots,T_n\}$ be $n$ perturbation types.
Each type~$T_i$ is applied at a discrete severity level
$\theta_i\in\{0,\ldots,\ell{-}1\}$, with $\theta_i{=}0$
meaning no perturbation.
A \emph{perturbation configuration}
$\bm{\theta}=(\theta_1,\ldots,\theta_n)$ specifies one
severity level per perturbation type, defining the
\emph{test space} $\Theta=\{0,\ldots,\ell{-}1\}^n$.
Applying $\bm{\theta}$ to an input $x$ composes the
selected perturbations in a fixed sequence,
$\pi_{\bm{\theta}}(x)=
T_n^{\theta_n}\!\circ\cdots\circ T_1^{\theta_1}(x)$,
where $T_i^{\theta_i}$ denotes perturbation type $T_i$
at severity level $\theta_i$.
The same configuration is applied to every input
in $\mathcal{D}$ to obtain the perturbed test dataset
$\mathcal{T}_{\bm{\theta}}=
\{\pi_{\bm{\theta}}(x)\mid x\in\mathcal{D}\}$.
The all-zero configuration $\bm{0}$ specifies no
perturbations.
In our experiments, $n{=}4$ and $\ell{=}6$,
so $|\Theta|=6^4=1{,}296$.

The \emph{perturbation order} denotes the number of
active perturbation types.
We use $\Theta_k$ to denote configurations with exactly
$k$ non-zero severity levels.
For example, $(0,2,0,3)$ is a second-order configuration
that applies $T_2$ and $T_4$ at severity levels two
and three, respectively.
Severity levels are defined separately for each
perturbation type; the same numerical level does
not necessarily indicate the same perturbation
strength across types.
\newcommand{\graycomment}[1]{{\textcolor{darkgray}{#1}}}
\SetCommentSty{graycomment}
\SetKwComment{Comment}{$\triangleright$\ }{}
\SetKwProg{Fn}{Procedure}{:}{}
\SetKwFunction{Search}{Search}
\SetKwFunction{Query}{Query}
\DontPrintSemicolon



\begin{algorithm}[!t]
\small
\caption{The \textsc{Search} procedure}
\label{alg:search}
\KwIn{proposal budget $B$, test space $S$,
objectives $O$, population size $\Pi$,
initial cache $\mathcal{E}'$,
heuristic $\mathsf{Next}$}
\KwOut{evaluation cache $\mathcal{E}$}

$\mathcal{E}_w\leftarrow
\operatorname{copy}(\mathcal{E}')$\;
$P\leftarrow\emptyset$\;
$T\leftarrow[\,]$\;

\While{$|T|<B$ and optimiser has not terminated}{
    $(P',A)\leftarrow
    \mathsf{Next}(P,S,O,\Pi,\mathcal{E}_w)$
    \Comment*[r]{Updates cache}
    Append $A$ to $T$\;
    $P\leftarrow P'$\;
}

$T\leftarrow T[1:\min(B,|T|)]$
\Comment*[r]{Retain budgeted proposals}

$\mathcal{E}\leftarrow\mathcal{E}'\cup
\{(\bm{\theta},\mathcal{E}_w[\bm{\theta}]):
\bm{\theta}\in T\}$\;

\Return{$\mathcal{E}$}\;
\end{algorithm}

\begin{algorithm}[!t]
\small
\caption{The \textsc{Query} procedure}
\label{alg:query}
\KwIn{query $Q$, proposal budget $B_Q$, test space $S$,
objectives $O$, population size $\Pi$,
initial cache $\mathcal{E}'$,
heuristic $\mathsf{Next}$}
\KwOut{recovered local Pareto front
$\widehat{\mathcal{P}}_Q$}

$S_Q\leftarrow
\{\bm{\theta}\in S\setminus\{\bm{0}\}:
Q(\bm{\theta})=\mathrm{true}\}$
\Comment*[r]{Query region}

$\Pi_Q\leftarrow
\max(2,\mathrm{round}(\frac{\Pi}{|S|}|S_Q|))$
\Comment*[r]{Local population}

$\mathcal{E}_Q\leftarrow
\textsc{Search}(B_Q,S_Q,O,\Pi_Q,
\mathcal{E}',\mathsf{Next})$\;

$\widehat{\mathcal{P}}_Q\leftarrow
\mathrm{ND}(\mathcal{E}_Q\cap S_Q)$
\Comment*[r]{Local front}

\Return{$\widehat{\mathcal{P}}_Q$}\;
\end{algorithm}

\subsection{Objectives}
\label{sec:objectives}

Each configuration is evaluated on the test dataset
using task-performance degradation and input fidelity
as objectives.

\emph{Performance degradation} measures the reduction
in model performance from the clean to the perturbed
test dataset.
Let $\psi$ denote a task-specific performance measure
(e.g., classification accuracy), where higher values
indicate better performance.
For a configuration $\bm{\theta}$, we define

\begin{equation}
  \label{eq:delta}
  d(\bm{\theta})=
  \max\!\bigl(\psi(\mathcal{D})-
  \psi(\mathcal{T}_{\bm{\theta}}),\,0\bigr).
\end{equation}

If model performance remains unchanged or improves
after perturbation, the degradation is zero.

\emph{Input fidelity} quantifies similarity between
the original and perturbed inputs, measured by
$\phi(\mathcal{T}_{\bm{\theta}},\mathcal{D})$.
We instantiate $\phi$ with SSIM and KID for images,
and chrF and BERT-F1 for text and code.
Input fidelity guides the search towards configurations
that expose potential model weaknesses while retaining
input similarity. Independent assessment of ground-truth
preservation~\cite{riccio2023invalid} is beyond the scope
of this study.
For experimental consistency, both measurements are
min--max normalised using precomputed full-space
extrema over $\Theta$, yielding objectives
$\updelta(\bm{\theta})$ and $\uprho(\bm{\theta})$,
respectively, in $[0,1]$.
For KID, we reverse the normalised values.
Both objectives are maximised.
Online normalisation is an alternative, although
its impact on search behaviour remains unexplored.
Given these two objectives, we compare configurations
by Pareto dominance.
A configuration $\bm{\theta}'$ \emph{dominates}
$\bm{\theta}$ if
$\updelta(\bm{\theta}')\geqslant\updelta(\bm{\theta})$
and
$\uprho(\bm{\theta}')\geqslant\uprho(\bm{\theta})$,
with at least one inequality strict.
Unlike global analysis, local analysis also considers
configurations that do not reduce model performance,
as they may reveal relevant trade-offs within the
region of interest. Local-only Pareto configurations
are therefore either excluded by the global degradation
criterion or dominated by configurations outside the
query region.

The \emph{global Pareto front} $\mathcal{P}^*$
is the set of non-dominated configurations among them.
Since fidelity values may have different interpretations
across datasets and fidelity measures, we do not impose
a fixed fidelity threshold.
Instead, we seek Pareto-optimal configurations that
represent different trade-offs between performance
degradation and input fidelity.
We use NSGA-II~\cite{deb2002fast} as the default search
heuristic, which employs non-dominated sorting and
crowding distance to approximate the Pareto front.

\subsection{Global Search}
\label{sec:global-search}

At the start, \sys searches the full test space $\Theta$
to explore trade-offs between performance degradation
and input fidelity.
The global search is initiated as
$\textsc{Search}(B_g,\Theta,\{\updelta,\uprho\},
\Pi,\emptyset,\mathsf{NSGA2})$,
where $B_g$ is the global proposal budget, $\Pi$ is the
population size, and $\mathsf{NSGA2}$ is the NSGA-II
search heuristic.

Algorithm~\ref{alg:search} presents the general
\textsc{Search} procedure, where $S$ is the search
space, $O$ is the set of objectives, and $\mathcal{E}'$
is the initial evaluation cache.
Given the current population $P$, the function $\mathsf{Next}$
returns the updated population $P'$ and the ordered sequence
of proposals $A$.
When the cache is empty, NSGA-II initialises the
population randomly and uses non-dominated sorting
and crowding distance to guide subsequent generations.
For each proposed configuration, $\mathsf{Next}$
retrieves its objective values from the working cache
$\mathcal{E}_w$ if previously evaluated; otherwise, it
computes and stores them in $\mathcal{E}_w$.
The ordered trace $T$ records all proposals in $A$,
including repetitions. Only distinct
configurations absent from the initial cache count
as new evaluations. Search proceeds until the proposal
budget $B$ is reached or the optimiser terminates.
If the final generation exceeds $B$, the proposal
trace is truncated after objective evaluation, and
only the first $B$ proposals are retained for
metric computation and cache construction. Thus, $B$ defines the proposal horizon rather than
a strict limit on objective evaluations. The procedure returns the initial cache augmented by
retained evaluations. In set operations, caches denote their configuration keys.
Let $\mathrm{ND}$ extract non-dominated configurations
from a set, retaining objective-space ties.
The \emph{recovered global Pareto front}
$\widehat{\mathcal{P}}$ follows as
\[
\widehat{\mathcal{P}} =
\mathrm{ND}(\{\bm{\theta}\in\mathcal{E}:
d(\bm{\theta})>0\}).
\]
Since non-dominance is determined only among retained
configurations, the recovered front may contain
configurations dominated by unexplored configurations.
Cached configurations remain available for
structural queries.
\subsection{Query-Guided Local Search}
\label{sec:query}
\label{sec:local_search}

While global search explores trade-offs across the
full test space, a tester may want to investigate
specific perturbation conditions.
For example, what trade-offs can be found when
exactly three perturbation types are combined?
We formalise such requests as \emph{structural queries}.
Each query $Q$ defines a query region
$S_Q=\{\bm{\theta}\in S\setminus\{\bm{0}\}:
Q(\bm{\theta})=\mathrm{true}\}$.
For $S=\Theta$, we denote this region by $\Theta_Q$.
In the above example, $(0,2,3,1)$ satisfies the query,
whereas $(0,2,0,1)$ does not.

To answer a query, \sys invokes \textsc{Query}
(Algorithm~\ref{alg:query}), which calls \textsc{Search}
with the query proposal budget $B_Q$,
query region $\Theta_Q$, region-specific population
size $\Pi_Q$, and evaluation cache $\mathcal{E}$
obtained from global search.
For NSGA-II, $\Pi_Q$ approximately preserves the global
population-to-space ratio.
The initial population is constructed from previously
evaluated configurations within the region, with any
remaining positions filled randomly.
Each candidate is represented by an index into the
query region, ensuring that all proposed configurations
satisfy $Q$.
Previously computed objective values are reused,
and only previously unseen configurations require
evaluation.
From the updated cache $\mathcal{E}_Q$, we obtain
the \emph{recovered local Pareto front}
$\widehat{\mathcal{P}}_Q =
\mathrm{ND}(\mathcal{E}_Q\cap\Theta_Q)$.
The reference local front is
$\mathcal{P}_Q^*=\mathrm{ND}(\Theta_Q)$.
Unlike the global Pareto front, the local Pareto
front may contain perturbed configurations that
do not reduce model performance.
A configuration dominated in the full test space
may also be non-dominated within a query region.
Structural queries therefore allow testers to examine
trade-offs that may not appear on the global Pareto
front.
We investigate queries based on perturbation orders
and severity levels in \S\ref{sec:evaluation}.
Queries based on measured objective values are out of scope.

\begin{table*}[t]
\centering\small
\caption{Benchmark datasets, models, perturbations,
evaluation metrics, and nominal performance.}
\label{tab:benchmarks}
\resizebox{0.99\textwidth}{!}{%
\begin{tabular}{@{}llrllllr@{}}
\toprule
& Dataset $\mathcal{D}$ & Size & Model & Perturbations & Fidelity $\phi$ & Task $\psi$ & Nominal clean \\
\midrule
\imagenetSymb & Tiny-ImageNet & 10{,}000 & CaiT-S36 & speckle noise, glass blur, brightness, pixelate & KID, SSIM & Accuracy & 86.7\% \\
\qqpSymb & QQP & 1{,}000 & RoBERTa & synonym, contraction, typo, punctuation & BERT-F1, chrF & Accuracy & 91.2\% \\
\mbppSymb & MBPP & 974 & CodeGen-2B-mono & butterfingers, char case, whitespace, newline & BERT-F1, chrF & $\mathrm{Pass}@1$ & 31.9\% \\
\tsignSymb & GTSRB & 12{,}630 & CNN-SE & darken, codec error, gaussian blur, exposure & KID, SSIM & Accuracy & 97.6\% \\
\bottomrule
\end{tabular}}
\end{table*}



\section{Evaluation}
\label{sec:evaluation}

We address three research questions:
(i) How effectively and efficiently do
search methods recover the global Pareto front
$\mathcal{P}^*$ (\S\ref{sec:rq1})?;
(ii) Is either objective alone sufficient to recover
$\mathcal{P}^*$ (\S\ref{sec:rq2})?;
and (iii) Can structural queries reveal region-specific
trade-offs while reusing previous evaluations
(\S\ref{sec:rq5})?

\subsection{Experimental Setup}
\label{sec:setup}

\paragraph{Benchmarks.}
Table~\ref{tab:benchmarks} summarises the four
benchmarks, models, perturbation types, input
fidelity metrics $\phi$, task-performance metrics
$\psi$, and nominal clean-set performance.
For code generation, nominal performance is reported
using Pass@1, while degradation is computed using
$\mathrm{RP}_5@1$.
Each benchmark uses four perturbation types with
five active severity levels (0 denotes no perturbation),
yielding $|\Theta|=6^4=1{,}296$ configurations.

\begin{enumerate}
\item
\textbf{Image classification}
({\footnotesize \imagenetSymb}).
We evaluate CaiT-S36~\cite{touvron2021going}
on 10{,}000 Tiny-ImageNet validation
images~\cite{deng2024tinyimagenet}.
We use the \text{imagecorruptions} library
to apply the ImageNet-C perturbations at their
predefined severity levels~\cite{imagenetc,imagecorruptions}.

\item
\textbf{Traffic sign recognition}
({\footnotesize \tsignSymb}).
We evaluate \textsf{CNN-SE}~\cite{Neonithinar_GTRSB}
on the full GTSRB test set of 12{,}630 images
across 43 classes~\cite{stallkamp2011german}.
We apply perturbations representing adverse
imaging conditions~\cite{temel2018traffic,yan2023traffic,aldoski2025traffic},
following the CURE-TSD severity scale%
~\cite{olivesgatech_CURETSD}.

\item
\textbf{Paraphrase detection}
({\footnotesize \qqpSymb}).
We evaluate
$\textsf{RoBERTa}_{\textsf{base}}$%
~\cite{roberta-base-qqp}
on 1{,}000 Quora Question Pairs (QQP),
labelled for semantic equivalence%
~\cite{wang2018glue}.
We use TextAttack~\cite{morris2020textattack}
to apply lexical and character-level perturbations,
with severity representing 1--5 edits per question pair.

\item
\textbf{Code generation}
({\footnotesize \mbppSymb}).
We evaluate \textsf{CodeGen-2B-mono}%
~\cite{nijkamp2022codegen}
on 974 MBPP problems~\cite{austin2021program}.
Following ReCode~\cite{wang2023recode}, we report
Pass@1 as nominal performance and use $\mathrm{RP}_5@1$
to assess robustness across five perturbation variants.
For degradation, the clean-configuration score
(31.9\%) serves as the reference performance.
The severity settings are detailed in
Appendix~\ref{app:severity}.
\end{enumerate}

\paragraph{Task performance and input fidelity.}
For each configuration $\bm{\theta}$, we measure
task performance $\psi(\mathcal{T}_{\bm{\theta}})$
and input fidelity
$\phi(\mathcal{T}_{\bm{\theta}},\mathcal{D})$
to compute the two search objectives.
For task performance, we use accuracy for
{\footnotesize \imagenetSymb},
{\footnotesize \tsignSymb}, and
{\footnotesize \qqpSymb}, and Robust Pass
(RP$_5$@1)~\cite{wang2023recode}
for {\footnotesize \mbppSymb}.
RP$_5$@1 measures the percentage of problems for
which the generated code passes the associated test
cases across all five randomly perturbed prompts.
For degradation, RP$_5$@1 is used consistently in
Equation~(1), while Pass@1 denotes nominal performance.

For input fidelity, we use two complementary
metrics per benchmark.
For image inputs, SSIM~\cite{wang2004image}
measures structural similarity between clean and
perturbed images,
whereas KID~\cite{binkowski2018demystifying}
measures distribution-level differences.
SSIM is averaged over the test set, and KID
is computed using a subset size of 1{,}000.
For textual inputs, chrF~\cite{popovic2015chrf}
measures character-level similarity, whereas
BERT-F1~\cite{zhang2020bertscore}
measures similarity between clean and perturbed
inputs using contextual embeddings extracted from
$\textsf{RoBERTa}_{\textsf{base}}$ for QQP and
$\textsf{CodeBERT}_{\textsf{base}}$%
~\cite{feng2020codebert} for MBPP.
As defined earlier, objectives are normalised
to $[0,1]$, with larger values indicating greater
degradation and fidelity, respectively.

\begin{figure}[t]
\centering
\begin{minipage}{0.48\linewidth}
\includegraphics[width=\linewidth,trim={0 175 0 0},clip]{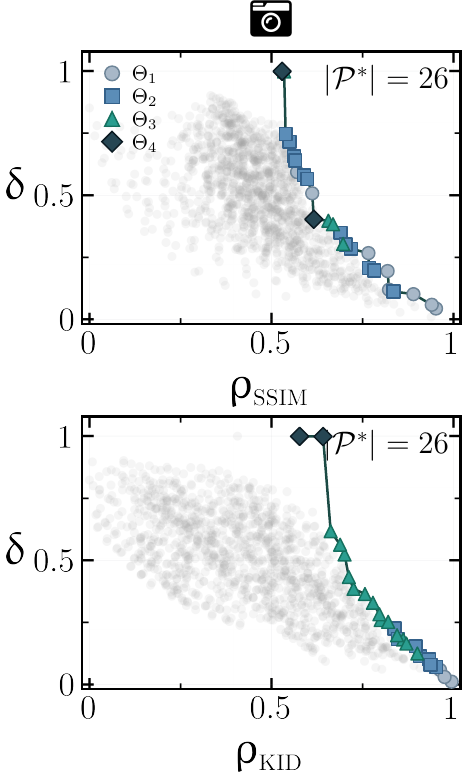}
\end{minipage}\hfill
\begin{minipage}{0.48\linewidth}
\includegraphics[width=0.93\linewidth,trim={0 175 0 0},clip]{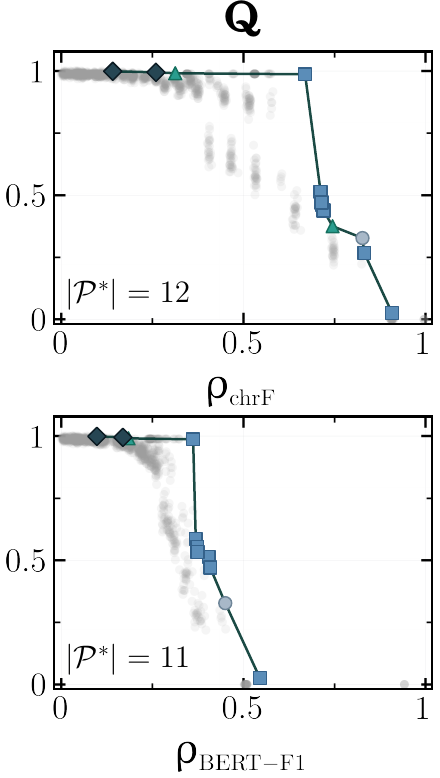}
\end{minipage}
\caption{Reference Pareto fronts: 
{\imagenetSymb} (SSIM) and {\qqpSymb} (chrF).}
\label{fig:pareto_examples}
\end{figure}

\paragraph{Reference Pareto fronts.}
For each benchmark and fidelity metric, we
exhaustively evaluate all 1,296 configurations.
Among configurations that reduce model performance,
we identify the non-dominated ones to obtain the
reference Pareto front $\mathcal{P}^*$ against
which search methods are evaluated. These fronts
are exact with respect to the measured objective values.
Table~\ref{tab:front_summary} reports the number of
reference Pareto configurations per order $k$,
$|\mathcal{P}^*\cap\Theta_k|$.
Figure~\ref{fig:pareto_examples} illustrates these
fronts, with coloured markers denoting
$\mathcal{P}^*\cap\Theta_k$ and grey points denoting
non-clean configurations outside the front.
Configurations with identical objective vectors overlap.

\begin{table}[t]
\centering
\small
\caption{Reference Pareto fronts by perturbation order.}
\label{tab:front_summary}
\resizebox{0.89\linewidth}{!}{%
\setlength{\tabcolsep}{4pt}
\begin{tabular}{lrrrrrrrr}
\toprule
 & \multicolumn{2}{c}{\imagenetSymb}
 & \multicolumn{2}{c}{\qqpSymb}
 & \multicolumn{2}{c}{\mbppSymb}
 & \multicolumn{2}{c}{\tsignSymb} \\
\cmidrule(lr){2-3}
\cmidrule(lr){4-5}
\cmidrule(lr){6-7}
\cmidrule(lr){8-9}
Order ($k$) & SSIM & KID & chrF & BERT-F1
            & chrF & BERT-F1 & SSIM & KID \\
\midrule
1 &  8 &  3 & 1 & 1 &  1 &  6 &  3 &  2 \\
2 & 12 &  7 & 7 & 7 &  5 & 12 & 11 & 15 \\
3 &  4 & 14 & 2 & 1 & 13 &  5 & 24 & 10 \\
4 &  2 &  2 & 2 & 2 &  5 &  6 &  1 & 18 \\
\midrule
$|\mathcal{P}^*|$
  & 26 & 26 & 12 & 11 & 24 & 29 & 39 & 45 \\
\bottomrule
\end{tabular}}
\end{table}

\begin{table*}[t]
\centering
\caption{Search effectiveness and efficiency using SSIM and chrF.}
\label{tab:combined}

\footnotesize
\setlength{\tabcolsep}{3pt}
\renewcommand{\arraystretch}{1.10}

\resizebox{\textwidth}{!}{%
\begin{tabular}{l cccc cccc cccc}
\toprule

& \multicolumn{4}{c}{\textbf{AUC-Recall} $\uparrow$}
& \multicolumn{4}{c}{\textbf{AUC-HV} $\uparrow$}
& \multicolumn{4}{c}{\textbf{AUC-IGD+} $\downarrow$} \\

\cmidrule(lr){2-5}
\cmidrule(lr){6-9}
\cmidrule(lr){10-13}

Method
& \imagenetSymb & \qqpSymb & \mbppSymb & \tsignSymb
& \imagenetSymb & \qqpSymb & \mbppSymb & \tsignSymb
& \imagenetSymb & \qqpSymb & \mbppSymb & \tsignSymb \\

\midrule

\textbf{\sys}
& 0.70$\pm$0.02
& 0.64$\pm$0.03
& 0.69$\pm$0.03
& 0.71$\pm$0.02
& \underline{0.83}$\pm$0.01
& \underline{0.91}$\pm$0.01
& \textbf{0.96}$\pm$0.01
& \textbf{0.65}$\pm$0.00
& \underline{0.02}$\pm$0.00
& \underline{0.02}$\pm$0.00
& \textbf{0.01}$\pm$0.00
& \textbf{0.01}$\pm$0.00 \\

Greedy Search
& 0.57$\pm$0.07
& \underline{0.68}$\pm$0.06
& 0.68$\pm$0.06
& \underline{0.73}$\pm$0.04
& 0.80$\pm$0.01
& \underline{0.91}$\pm$0.01
& 0.94$\pm$0.02
& \textbf{0.65}$\pm$0.00
& 0.03$\pm$0.01
& \textbf{0.01}$\pm$0.00
& \textbf{0.01}$\pm$0.00
& \textbf{0.01}$\pm$0.00 \\

Genetic Algorithm
& 0.55$\pm$0.03
& \textbf{0.70}$\pm$0.04
& 0.64$\pm$0.05
& 0.69$\pm$0.02
& 0.81$\pm$0.01
& \underline{0.91}$\pm$0.01
& \textbf{0.96}$\pm$0.01
& \textbf{0.65}$\pm$0.00
& \underline{0.02}$\pm$0.00
& \textbf{0.01}$\pm$0.00
& \textbf{0.01}$\pm$0.00
& \textbf{0.01}$\pm$0.00 \\

Random Search
& 0.51$\pm$0.05
& 0.52$\pm$0.08
& 0.51$\pm$0.04
& 0.51$\pm$0.02
& 0.82$\pm$0.02
& 0.90$\pm$0.01
& \underline{0.95}$\pm$0.01
& \underline{0.64}$\pm$0.00
& \underline{0.02}$\pm$0.00
& \underline{0.02}$\pm$0.01
& \textbf{0.01}$\pm$0.00
& \textbf{0.01}$\pm$0.00 \\

MCMC
& 0.47$\pm$0.03
& 0.64$\pm$0.05
& 0.66$\pm$0.03
& 0.49$\pm$0.05
& 0.81$\pm$0.01
& \underline{0.91}$\pm$0.01
& \textbf{0.96}$\pm$0.01
& \underline{0.64}$\pm$0.01
& 0.03$\pm$0.00
& \underline{0.02}$\pm$0.00
& \textbf{0.01}$\pm$0.00
& \underline{0.02}$\pm$0.01 \\

R-NSGA-II
& \underline{0.71}$\pm$0.02
& 0.65$\pm$0.05
& \underline{0.71}$\pm$0.03
& 0.72$\pm$0.03
& 0.82$\pm$0.01
& \underline{0.91}$\pm$0.01
& \textbf{0.96}$\pm$0.01
& \textbf{0.65}$\pm$0.00
& \underline{0.02}$\pm$0.00
& \underline{0.02}$\pm$0.00
& \textbf{0.01}$\pm$0.00
& \textbf{0.01}$\pm$0.00 \\

MOEA/D
& \textbf{0.82}$\pm$0.02
& 0.64$\pm$0.08
& \textbf{0.77}$\pm$0.02
& \textbf{0.84}$\pm$0.02
& \underline{0.83}$\pm$0.01
& \underline{0.91}$\pm$0.01
& \textbf{0.96}$\pm$0.00
& \textbf{0.65}$\pm$0.00
& \textbf{0.01}$\pm$0.00
& \textbf{0.01}$\pm$0.00
& \textbf{0.01}$\pm$0.00
& \textbf{0.01}$\pm$0.00 \\

TPE
& 0.61$\pm$0.03
& 0.62$\pm$0.09
& 0.67$\pm$0.06
& 0.54$\pm$0.07
& \textbf{0.84}$\pm$0.00
& \textbf{0.92}$\pm$0.01
& \textbf{0.96}$\pm$0.01
& \textbf{0.65}$\pm$0.00
& \textbf{0.01}$\pm$0.00
& \textbf{0.01}$\pm$0.00
& \textbf{0.01}$\pm$0.00
& \textbf{0.01}$\pm$0.00 \\

\midrule

& \multicolumn{4}{c}{\textbf{Coverage} $\uparrow$}
& \multicolumn{4}{c}{\textbf{Space} $\downarrow$}
& \multicolumn{4}{c}{\textbf{Budget} $\downarrow$} \\

\cmidrule(lr){2-5}
\cmidrule(lr){6-9}
\cmidrule(lr){10-13}

Method
& \imagenetSymb & \qqpSymb & \mbppSymb & \tsignSymb
& \imagenetSymb & \qqpSymb & \mbppSymb & \tsignSymb
& \imagenetSymb & \qqpSymb & \mbppSymb & \tsignSymb \\

\midrule

\textbf{\sys}
& \textbf{1.00}$\pm$0.00
& \underline{0.99}$\pm$0.03
& \underline{0.98}$\pm$0.02
& \textbf{1.00}$\pm$0.00
& 0.54$\pm$0.04
& \underline{0.78}$\pm$0.13
& \textbf{0.77}$\pm$0.22
& 0.49$\pm$0.02
& \textbf{0.16}$\pm$0.03
& \underline{0.51}$\pm$0.28
& \underline{0.68}$\pm$0.38
& \textbf{0.16}$\pm$0.03 \\

Greedy Search
& 0.85$\pm$0.09
& 0.98$\pm$0.03
& 0.92$\pm$0.06
& 0.94$\pm$0.04
& 0.97$\pm$0.07
& 0.81$\pm$0.10
& 0.96$\pm$0.08
& 0.94$\pm$0.13
& 0.98$\pm$0.04
& 0.69$\pm$0.20
& 0.96$\pm$0.07
& 0.95$\pm$0.14 \\

Genetic Algorithm
& 0.77$\pm$0.06
& 0.97$\pm$0.04
& 0.87$\pm$0.04
& \underline{0.99}$\pm$0.01
& 1.00$\pm$0.00
& \textbf{0.73}$\pm$0.22
& 1.00$\pm$0.00
& 0.70$\pm$0.20
& 1.00$\pm$0.00
& 0.70$\pm$0.30
& 1.00$\pm$0.00
& 0.64$\pm$0.31 \\

Random Search
& \textbf{1.00}$\pm$0.00
& \textbf{1.00}$\pm$0.00
& \textbf{1.00}$\pm$0.00
& \textbf{1.00}$\pm$0.00
& 0.97$\pm$0.03
& 0.92$\pm$0.04
& 0.96$\pm$0.04
& 0.98$\pm$0.01
& 0.19$\pm$0.01
& \textbf{0.18}$\pm$0.01
& \textbf{0.19}$\pm$0.01
& \underline{0.20}$\pm$0.00 \\

MCMC
& \underline{0.91}$\pm$0.05
& 0.97$\pm$0.03
& 0.97$\pm$0.03
& 0.95$\pm$0.03
& 1.00$\pm$0.00
& 0.85$\pm$0.14
& \underline{0.94}$\pm$0.08
& 0.99$\pm$0.01
& 1.00$\pm$0.00
& 0.71$\pm$0.28
& 0.89$\pm$0.17
& 0.97$\pm$0.06 \\

R-NSGA-II
& \textbf{1.00}$\pm$0.00
& 0.97$\pm$0.06
& 0.96$\pm$0.01
& \textbf{1.00}$\pm$0.00
& \underline{0.50}$\pm$0.03
& \underline{0.78}$\pm$0.15
& 0.95$\pm$0.14
& \underline{0.48}$\pm$0.03
& \underline{0.18}$\pm$0.03
& 0.61$\pm$0.28
& 0.93$\pm$0.22
& \textbf{0.16}$\pm$0.03 \\

MOEA/D
& \textbf{1.00}$\pm$0.00
& 0.74$\pm$0.09
& 0.90$\pm$0.02
& \textbf{1.00}$\pm$0.00
& \textbf{0.28}$\pm$0.02
& 1.00$\pm$0.00
& 1.00$\pm$0.00
& \textbf{0.29}$\pm$0.02
& 0.45$\pm$0.16
& 1.00$\pm$0.00
& 1.00$\pm$0.00
& 0.56$\pm$0.14 \\

TPE
& 0.72$\pm$0.05
& 0.74$\pm$0.11
& 0.81$\pm$0.09
& 0.65$\pm$0.07
& 1.00$\pm$0.00
& 1.00$\pm$0.00
& 1.00$\pm$0.00
& 1.00$\pm$0.00
& 1.00$\pm$0.00
& 1.00$\pm$0.00
& 1.00$\pm$0.00
& 1.00$\pm$0.00 \\

\bottomrule
\end{tabular}%
}
\end{table*}

\paragraph{Experimental protocol.}
To isolate search behaviour from model inference
costs, we conduct the search experiments using
precomputed configuration-level objective values.
Reported savings therefore concern distinct
configuration evaluations rather than runtime.
For each benchmark--fidelity setting, we run each
method with ten random seeds and a common proposal
budget of $B_g=5|\Theta|=6{,}480$.
We use a large proposal budget to observe search
behaviour from initial exploration to eventual
Pareto front recovery, accounting for repeated
proposals.
In practice, the tester specifies the proposal budget
according to available testing resources.
Reference Pareto fronts are used for hyperparameter
selection and evaluation but do not guide or terminate
search runs.

\paragraph{Search methods.}
We compare eight methods to investigate how different
search strategies affect Pareto front recovery.

\emph{Multi-objective search.}
\sys uses NSGA-II~\cite{deb2002fast}, which guides
search through non-dominated sorting and maintains
diversity through crowding distance.
We use simulated binary crossover ($\eta_c=1$),
polynomial mutation ($\eta_m=5$), and population
size $\Pi=110$.
R-NSGA-II~\cite{deb2006reference} guides search
towards a reference point, set to $(0.5,0.5)$,
whereas MOEA/D~\cite{zhang2007moead} decomposes
the multi-objective problem into scalar subproblems,
using 110 uniformly distributed weight vectors
and the default decomposition.
We selected the NSGA-II parameters through a
64-combination grid search over
$\eta_c,\eta_m\in\{1,5,10,15\}$ and
$\Pi\in\{20,50,80,110\}$, prioritising complete
Pareto front recovery across benchmark--fidelity
settings.
The selected parameters ($\eta_c=1$, $\eta_m=5$,
$\Pi=110$) are fixed across all benchmarks and
shared with evolutionary baselines where applicable.
Systematic hyperparameter tuning focused on NSGA-II
using the evaluation benchmarks. The comparison
therefore reflects the selected settings rather than
the best performance of each optimiser.

\emph{Scalar-objective search.}
To investigate whether combining both objectives
into a single score is sufficient for Pareto front
recovery, we compare four methods using
$s(\bm{\theta})=\min(\updelta(\bm{\theta}),
\uprho(\bm{\theta}))$.
Greedy Search explores neighbouring configurations,
while Genetic Algorithm (GA)~\cite{holland1992adaptation}
evolves a population through selection, crossover,
and mutation.
Markov Chain Monte Carlo (MCMC) samples
configurations with a preference for higher scores,
using $\beta=5$ and four chains of DiscreteHMCGibbs
implemented in NumPyro~\cite{phan2019composable}
with NUTS~\cite{hoffman2014no}.
Tree-structured Parzen Estimator
(TPE)~\cite{bergstra2011algorithms} uses probabilistic
models to guide subsequent proposals.

\emph{Unguided search.}
Random Search provides a baseline for assessing
the benefit of objective-guided search, sampling
without replacement within each permutation of
$\Theta$.

\paragraph{Evaluation metrics.}
We assess effectiveness through Pareto configuration
recovery and objective-space approximation, and
efficiency through complete recovery costs.

\emph{Pareto configuration recovery.}
Recall measures the fraction of reference Pareto configurations
recovered among configurations evaluated.
Coverage denotes the final Recall.

\emph{Objective-space approximation.}
Hypervolume (HV)~\cite{zitzler1999}
measures the objective-space volume dominated by the
recovered front relative to a reference point, whereas
Inverted Generational Distance Plus
(IGD+)~\cite{ishibuchi2015igdplus}
measures the distance from the reference front to the
recovered front, accounting for Pareto dominance.
We compute both indicators using
\texttt{pymoo}~\cite{blank2020pymoo},
transforming the maximisation objectives into
$(1-\updelta(\bm{\theta}),1-\uprho(\bm{\theta}))$
to follow its minimisation convention.
We use an HV reference point of $(1.1,1.1)$
and the objective vectors of $\mathcal{P}^*$ as
the IGD+ reference front.
Higher HV and lower IGD+ indicate better approximation.

\emph{Search progression.}
We compute the area under the curve (AUC) for Recall,
HV, and IGD+ against the number of distinct configurations
evaluated. Higher AUC is preferable for Recall and HV,
while lower is preferable for IGD+.

\emph{Recovery cost.}
Space and Budget measure the fractions of the
configuration space and recorded proposal budget
required to achieve complete reference Pareto set
recovery, respectively.
Runs that fail to achieve complete recovery are
assigned the maximum cost of one for both measures.
We report the mean and  standard deviation
over ten seeds. Computational details, additional results,
and search progression curves are provided in
Appendix~\ref{app:metrics}.

\begin{figure*}[t]
\centering
\setlength{\tabcolsep}{0pt}
\resizebox{0.9\textwidth}{!}{%
\begin{tabular}{cccc}
\includegraphics[width=0.26\textwidth]{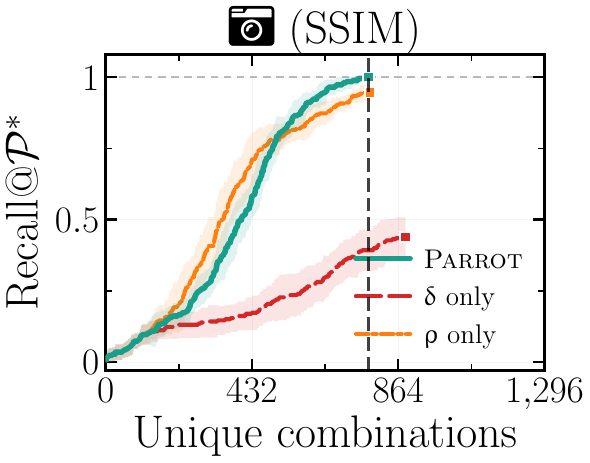} &
\includegraphics[width=0.24\textwidth]{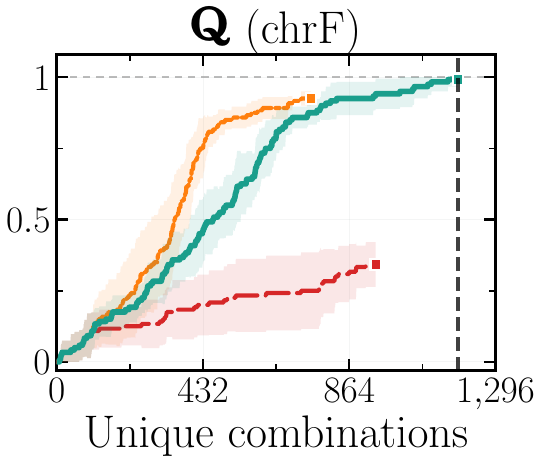} &
\includegraphics[width=0.24\textwidth]{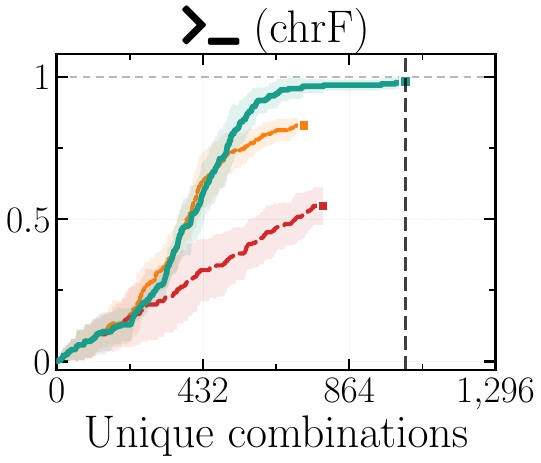} &
\includegraphics[width=0.24\textwidth]{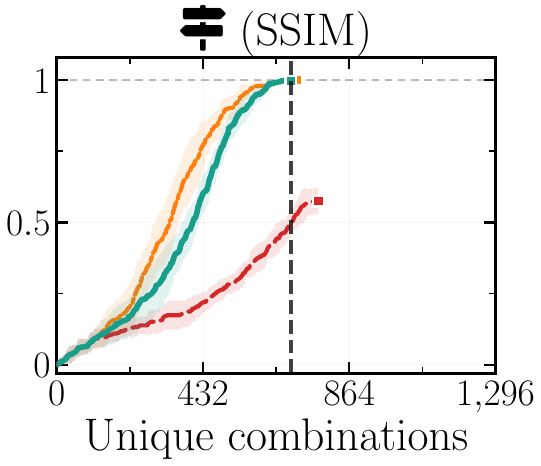}
\end{tabular}}
\caption{Pareto front recovery under bi-objective
and single-objective search.}
\label{fig:ablation}
\end{figure*}


\subsection{RQ1: Search effectiveness and efficiency}
\label{sec:rq1}
Table~\ref{tab:combined} reports search effectiveness
and efficiency using SSIM and chrF, with corresponding
KID and BERT-F1 results in
Table~\ref{tab:additional_metrics}.
Bold and underlined values indicate the best and
second-best distinct displayed means, respectively.
Figures~\ref{fig:progression_primary}--\ref{fig:progression_igd}
in \ref{app:metrics} show the progression of Recall, HV, and IGD+.

\paragraph{Pareto configuration recovery.}
\sys achieves mean AUC-Recall values of
0.64--0.71, outperforming Random Search across
all eight benchmark--fidelity settings.
MOEA/D achieves the highest displayed AUC-Recall
in six settings, whereas GA and Greedy Search lead
on {\qqpSymb} using chrF and BERT-F1, respectively.
However, stronger early recovery does not necessarily
translate into higher final Coverage or lower recovery
costs. While \sys achieves mean Coverage of
0.98--1.00 and R-NSGA-II achieves 0.96--1.00,
MOEA/D ranges from 0.74 to 1.00.
Random Search achieves complete recovery but incurs
consistently higher Space costs than \sys.
Across the eight settings, \sys achieves mean
Space and Budget costs of 0.49--0.78 and
0.16--0.68, respectively.
This balance between final recovery and cost
motivates the choice of NSGA-II as the
default optimiser.

\paragraph{Objective-space approximation.}
The differences between methods are less pronounced
for AUC-HV and AUC-IGD+ than for AUC-Recall.
For example, on {\footnotesize \imagenetSymb}
using SSIM, TPE achieves an AUC-HV of 0.84
compared with 0.83 for \sys, despite substantially
lower Coverage (0.72 versus 1.00).
The progression curves similarly show that HV
and IGD+ approach their reference targets before
all reference Pareto configurations are recovered.
A search can approximate the
objective-space geometry without recovering every
configuration on the reference front.
These indicators complement, rather than replace,
configuration-level Recall.

\paragraph{Search efficiency.}
\sys achieves mean penalised Space values of
0.49--0.78, compared with 0.92--0.98 for
Random Search.
However, MOEA/D requires fewer distinct
evaluations in some settings.
For example, on {\footnotesize \imagenetSymb}
using SSIM, MOEA/D achieves a lower Space
than \sys (0.28 versus 0.54), but a higher
Budget (0.45 versus 0.16).
This illustrates how repeated proposals affect
search cost without increasing the number of
distinct configurations evaluated.
Since Random Search samples without replacement
within each permutation, it achieves complete recovery
within $|\Theta|$ proposals (at most $0.20$ of the
global proposal budget).
\paragraph{Finding.}
\textit{\sys consistently achieves high Coverage with
competitive Space and Budget costs, while accurate
objective-space approximation does not necessarily
imply complete Pareto configuration recovery.}


\subsection{RQ2: Bi-objective vs.\ single-objective search}
\label{sec:rq2}

We compare bi-objective search using NSGA-II, jointly
maximising $\updelta(\bm{\theta})$ and $\uprho(\bm{\theta})$,
against GA variants maximising either objective alone,
using the same population size $\Pi$ and proposal budget $B_g$.
We use GA as the single-objective counterpart, as
NSGA-II extends genetic algorithms to multi-objective
optimisation~\cite{deb2002fast}, although the two
also differ in their selection mechanisms.
Figure~\ref{fig:ablation} compares bi-objective and
single-objective search across the four benchmarks
using SSIM and chrF. Neither single-objective
variant consistently recovers $\mathcal{P}^*$.
Degradation-only search prioritises configurations
that reduce model performance, irrespective of
input fidelity.
Conversely, fidelity-only search prioritises input
similarity, potentially overlooking configurations
that expose model weaknesses.
Bi-objective search recovers a broader range of
degradation--fidelity trade-offs.
KID and BERT-F1 results are provided in Appendix~\ref{app:single}.
\paragraph{Finding.}
\textit{Across the evaluated settings, bi-objective
NSGA-II achieves broader Pareto configuration
recovery than the single-objective GA variants.}

\begin{table*}[t]
\centering
\caption{Reference local Pareto fronts across structural queries.}
\label{tab:query_summary}
\huge
\setlength{\tabcolsep}{16pt}
\renewcommand{\arraystretch}{0.8}

\resizebox{\textwidth}{!}{%
\begin{tabular}{@{}ll*{16}{r}@{}}
\toprule
 &  & \multicolumn{4}{c}{\imagenetSymb} & \multicolumn{4}{c}{\qqpSymb} & \multicolumn{4}{c}{\mbppSymb} & \multicolumn{4}{c}{\tsignSymb} \\
\cmidrule(lr){3-6}\cmidrule(lr){7-10}\cmidrule(lr){11-14}\cmidrule(lr){15-18}
 &  & \multicolumn{2}{c}{SSIM} & \multicolumn{2}{c}{KID} & \multicolumn{2}{c}{chrF} & \multicolumn{2}{c}{B-F1} & \multicolumn{2}{c}{chrF} & \multicolumn{2}{c}{B-F1} & \multicolumn{2}{c}{SSIM} & \multicolumn{2}{c}{KID} \\
\cmidrule(lr){3-4}\cmidrule(lr){5-6}\cmidrule(lr){7-8}\cmidrule(lr){9-10}\cmidrule(lr){11-12}\cmidrule(lr){13-14}\cmidrule(lr){15-16}\cmidrule(lr){17-18}
Query & Region & local & ovl & local & ovl & local & ovl & local & ovl & local & ovl & local & ovl & local & ovl & local & ovl \\
\midrule
$Q_{\mathrm{ord}}(1)$ & $20$ & 0 & 8 & 8 & 3 & 4 & 1 & 4 & 1 &5&1&6&6& 6 & 3 & 9 & 2 \\
$Q_{\mathrm{ord}}(2)$ & $150$ & 14 & 12 & 11 & 7 & 3 & 7 & 5 & 7 &11&5&5&12& 15 & 11 & 11 & 15 \\
$Q_{\mathrm{ord}}(3)$ & $500$ & 18 & 4 & 9 & 14 & 11 & 2 & 22 & 1 &2&13&12&5& 6 & 24 & 25 & 10 \\
$Q_{\mathrm{ord}}(4)$ & $625$ & 13 & 2 & 16 & 2 & 12 & 2 & 10 & 2 &9&5&10&6& 13 & 1 & 1 & 18 \\
\midrule
$Q_{\mathrm{lvl}}(\mathrm{low})$ & $80$ & 4 & 4 & 3 & 11 & 3 & 3 & 2 & 3 &10&0&9&7& 9 & 12 & 12 & 8 \\
$Q_{\mathrm{lvl}}(\mathrm{med})$ & $255$ & 9 & 6 & 11 & 16 & 5 & 7 & 3 & 9 &13&0&12&12& 13 & 18 & 17 & 20 \\
$Q_{\mathrm{lvl}}(\mathrm{high})$ & $81$ & 10 & 0 & 15 & 0 & 4 & 0 & 4 & 0 &5&1&7&0& 8 & 0 & 12 & 0 \\
\bottomrule
\end{tabular}}
\end{table*}

\begin{figure*}[t]
\centering
\resizebox{0.92\textwidth}{!}{\includegraphics{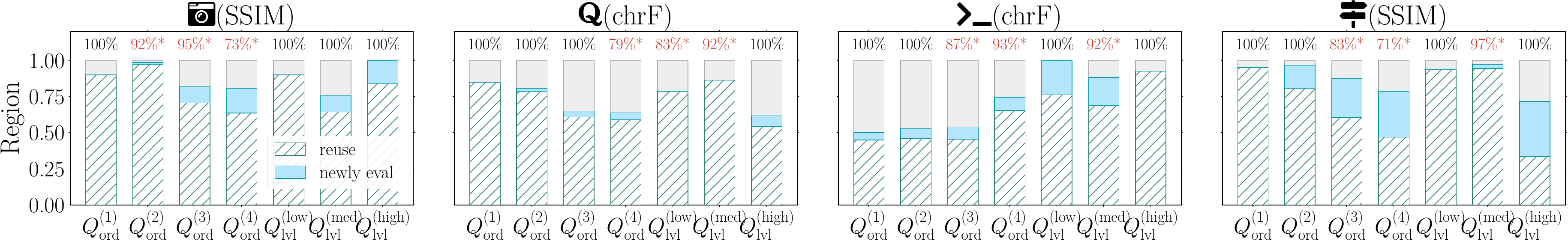}}
\caption{Evaluation reuse and local-front recovery.}
\label{fig:structural-all}
\end{figure*}

\subsection{RQ3: Structural queries and evaluation reuse}
\label{sec:rq5}

\paragraph{Structural queries.}
A single global search evaluates configurations
$\mathcal{E}\subseteq\Theta$, which \sys{} retains as
a cache.
A structural query restricts attention to a sub-region
$\Theta_Q\subseteq\Theta$ through an explicit predicate
over perturbation configurations.
For example, a tester may investigate failures involving
exactly three perturbation types or restrict testing to
lower severity levels.
Such queries require neither prior knowledge of the
Pareto front nor inspection of search trajectories.

We consider two query families.
\emph{Order queries} $Q_{\mathrm{ord}}(k)$ retain
configurations with exactly $k$ active perturbations,
i.e., $\mathrm{ord}(\bm{\theta})=|\{j:\theta_j>0\}|=k$,
yielding region sizes of 20, 150, 500, and 625
for $k=1,\dots,4$.
\emph{Severity queries} $Q_{\mathrm{lvl}}(L)$ restrict
severity levels to \emph{low} ($\theta_j\leq2$),
\emph{medium} ($\theta_j\leq3$), or
\emph{high} ($\theta_j\geq3$) for all $j$,
yielding 80, 255, and 81 non-clean configurations,
respectively.
These bounds refer to perturbation-specific ordinal
severity levels rather than equivalent distortion
magnitudes.
Low is nested within medium, while high overlaps
medium only at $(3,3,3,3)$.
For each query, the target is the reference local
Pareto front.
\paragraph{Query setup.}
Queries reuse the tuned NSGA-II operators
($\eta_c=1$, $\eta_m=5$), with a proposal budget
of $B_Q=1{,}000$ per query. Although $B_Q$ exceeds
each query region size, repeated proposals may
prevent complete recovery. The population size
is scaled to the query region
($\Pi_Q=\max(2,\mathrm{round}(0.085|\Theta_Q|))$),
approximately preserving the global
population-to-space ratio (8.5\%).
The initial population is drawn from cached
configurations within $\Theta_Q$ and supplemented
randomly when needed. Each query independently
reuses the same global evaluation cache, without
inheriting evaluations from previous queries.
We report single-run results for each query setting,
yielding 56 outcomes across all benchmarks and
fidelity metrics.

\paragraph{Region-specific trade-offs.}
Filtering the global Pareto front does not necessarily
recover the local Pareto front, since globally dominated
configurations may become non-dominated within a
restricted region.
Table~\ref{tab:query_summary} reports local-only
configurations (\textit{local},
$|\mathcal{P}_Q^*\setminus\mathcal{P}^*|$)
and global-front overlaps (\textit{ovl},
$|\mathcal{P}_Q^*\cap\mathcal{P}^*|$).
On {\footnotesize\imagenetSymb} using SSIM,
14 of the 26 order-two and 18 of the 22 order-three
local Pareto configurations are absent from the global
front.
Similarly, nine of the 15 medium-severity local Pareto
configurations are absent from the global front,
while all ten high-severity local Pareto configurations
lie outside it.
These configurations are either globally dominated
or excluded by the global positive-degradation criterion.
Thus, structural queries expose trade-offs that cannot
be obtained by filtering $\mathcal{P}^*$ alone.
Appendix~\ref{app:local_geometry} illustrates these
region-specific fronts.

\paragraph{Evaluation reuse and recovery.}
Figure~\ref{fig:structural-all} shows evaluation reuse
across seven structural queries using SSIM and chrF.
Hatched, blue, and grey bars denote reused, newly
evaluated, and unexplored configurations, respectively,
normalised by $|\Theta_Q|$.
Percentages above the bars indicate local-front recall,
with asterisks denoting incomplete recovery.
Across the 56 query settings reported in
Figure~\ref{fig:structural-all} and
Figure~\ref{fig:structural-secondary} in
Appendix~\ref{app:queries}, local-front recall ranges
from 71\% to 100\%, with complete recovery in 33 settings.
Although $B_Q$ exceeds every query region size,
repeated proposals can prevent complete recovery.
The proportion of reused evaluations reflects
the global proposal budget $B_g$.
Our analysis focuses on region-specific trade-offs
and evaluation reuse rather than efficiency gains
over cold-start or cache-only search.
\paragraph{Finding.}
\textit{Structural queries complement global Pareto analysis
by revealing region-specific degradation--fidelity
trade-offs absent from the global Pareto front, enabling
targeted robustness testing while reusing previous evaluations.}

\section{Discussion}
\label{sec:discussion}
The global proposal budget of $5|\Theta|$ provides an
experimental horizon rather than a recommended testing
budget. Our evaluation focuses on configuration recovery
and search costs, leaving scalability and runtime efficiency
in larger spaces for future investigation. We also assume
a fixed perturbation application sequence. Considering
permutations of active perturbations increases the test
space to $\sum_{r=0}^{n}\binom{n}{r}(\ell-1)^r r!$,
yielding 18,321 configurations for $n=4$ and $\ell=6$.
Sensitivity to application order remains unexplored.
Furthermore, input fidelity measures similarity rather
than semantic validity~\cite{riccio2023invalid},
necessitating independent semantic validation.

\section{Conclusion}
\label{sec:conclusion}

We presented \sys, a Pareto-guided framework for
configuration-level compositional robustness testing
that jointly considers performance degradation
and input fidelity.
Across four benchmarks and two fidelity metrics
per benchmark, \sys achieves mean Coverage of
98--100\% and mean penalised recovery costs
(Space) of 49--78\% of the configuration space.
Comparisons with seven alternative search methods
highlight the distinction between configuration
recovery, objective-space approximation, and
search efficiency.
Structural queries reveal region-specific trade-offs
absent from the global Pareto front while reusing
previous evaluations.
Future work will explore larger perturbation spaces,
application-order sensitivity, semantic validation,
and online testing efficiency.
\bibliography{aaai2027_final}

\clearpage
\onecolumn
\appendix

\renewcommand{\thesection}{Appendix \Alph{section}}

\setlength{\textfloatsep}{12pt}
\setlength{\floatsep}{10pt}
\setlength{\intextsep}{10pt}

\makeatletter
\setlength{\@fptop}{0pt}
\setlength{\@fpsep}{12pt}
\setlength{\@fpbot}{0pt plus 1fil}
\makeatother

\onecolumn
\setlength{\intextsep}{10pt}

\section{Perturbation Severities and Fixed Application Order}\label{app:severity}
All four benchmarks use four perturbation families, with ordinal severity
indices $\theta_j\in\{0,1,2,3,4,5\}$, and level zero denoting the
identity transformation. The transformations are composed in the fixed
benchmark-specific operator order stated in Table~\ref{tab:benchmarks}:
$\pi_{\bm\theta}(x)=T_4^{\theta_4}\circ\cdots\circ
T_1^{\theta_1}(x)$. The reported fronts therefore depend on the
fixed transformation sequence; different application orders may
produce different inputs and objective values. Equal severity indices
across perturbation families are not calibrated to equal distortion.

\paragraph{{\imagenetSymb}, {\tsignSymb}, and {\qqpSymb}.}
Tiny-ImageNet uses levels 1--5 of the selected ImageNet-C corruption
families; GTSRB uses the corresponding CURE-TSD severity scales.
QQP applies one to five edits per question pair for levels 1--5.
These transforms supply reproducible discrete testing conditions but
do not independently certify semantic or ground-truth-label preservation.

\paragraph{\mbppSymb\ (MBPP).}
For levels 1--5, butterfingers uses probability
$p\in\{0.05,0.10,0.15,0.20,0.25\}$ and character-case changes use
$p\in\{0.10,0.20,0.35,0.50,0.70\}$.
Whitespace insertion and deletion use
$(p_{\mathrm{add}},p_{\mathrm{del}})\in
\{(0.10,0.05),(0.15,0.07),(0.20,0.10),(0.25,0.12),(0.30,0.15)\}$;
newline insertion adds $n\in\{1,2,3,4,5\}$ lines.
These transformations alter the prompt text and may change its
semantics; measured chrF or BERT-F1 fidelity is not evidence of
prompt-level semantic equivalence.

\section{Evaluation Metrics}
\label{app:metrics}

\paragraph{Recall and Coverage.}
Let $\mathcal{E}_u$ denote the set of the first
$u$ distinct configurations evaluated.
Recall is computed as
\[
R(u)=
\frac{|\mathcal{E}_u\cap\mathcal{P}^*|}
     {|\mathcal{P}^*|}.
\]
Configurations with identical objective values
remain distinct for Recall.
Coverage denotes Recall at the end of the search.

\paragraph{HV and IGD+.}
We compute HV and IGD+ using \texttt{pymoo}
~\cite{blank2020pymoo}.
To follow its minimisation convention, we
transform the maximisation objectives into
\[
(1-\updelta(\bm{\theta}),
 1-\uprho(\bm{\theta})).
\]
HV uses a fixed reference point of $(1.1,1.1)$
across all benchmark--fidelity settings.
IGD+ uses the distinct objective vectors of
the reference Pareto front.
Both indicators are computed over the
non-dominated objective vectors of evaluated
configurations with positive performance
degradation.

\paragraph{Area under the curve.}
For each indicator $M\in\{R,\mathrm{HV},
\mathrm{IGD}^+\}$, we compute
\[
\mathrm{AUC}_M =
\frac{1}{|\Theta|-1}
\sum_{u=1}^{|\Theta|-1}
\frac{M(u)+M(u+1)}{2}.
\]
The AUC is computed over $u=1,\ldots,|\Theta|$,
excluding the initial state at $u=0$.
If fewer than $|\Theta|$ distinct configurations
are evaluated, the final indicator value is
carried forward over the remaining integration
horizon.
For any $u\geq 1$ with no evaluated configuration
having positive degradation, $\mathrm{HV}(u)=0$
and $\mathrm{IGD}^{+}(u)$ is computed using
$\mathcal{P}^*$ as the reference front and
$\{(1,1)\}$ as the approximation set.

\paragraph{Recovery cost.}
Let $u^*$ and $b^*$ denote the number of
distinct configurations and recorded proposals,
respectively, required to achieve complete
reference Pareto front recovery for the first time.
We compute
\[
\mathrm{Space} =
\begin{cases}
u^*/|\Theta|, & \text{if complete recovery occurs},\\
1, & \text{otherwise},
\end{cases}
\]
and
\[
\mathrm{Budget} =
\begin{cases}
b^*/B_g, & \text{if complete recovery occurs},\\
1, & \text{otherwise}.
\end{cases}
\]
Budget measures recorded proposals rather
than wall-clock time or all internal
objective-function accesses.

\paragraph{Aggregation.}
We report the arithmetic mean and population
standard deviation over ten seeds.
All tabulated values are rounded to two
decimal places.
Bold and underlined values indicate the
best and second-best distinct displayed
means, respectively.

\begin{figure}[!htbp]
    \centering

    \includegraphics[width=0.49\linewidth]
    {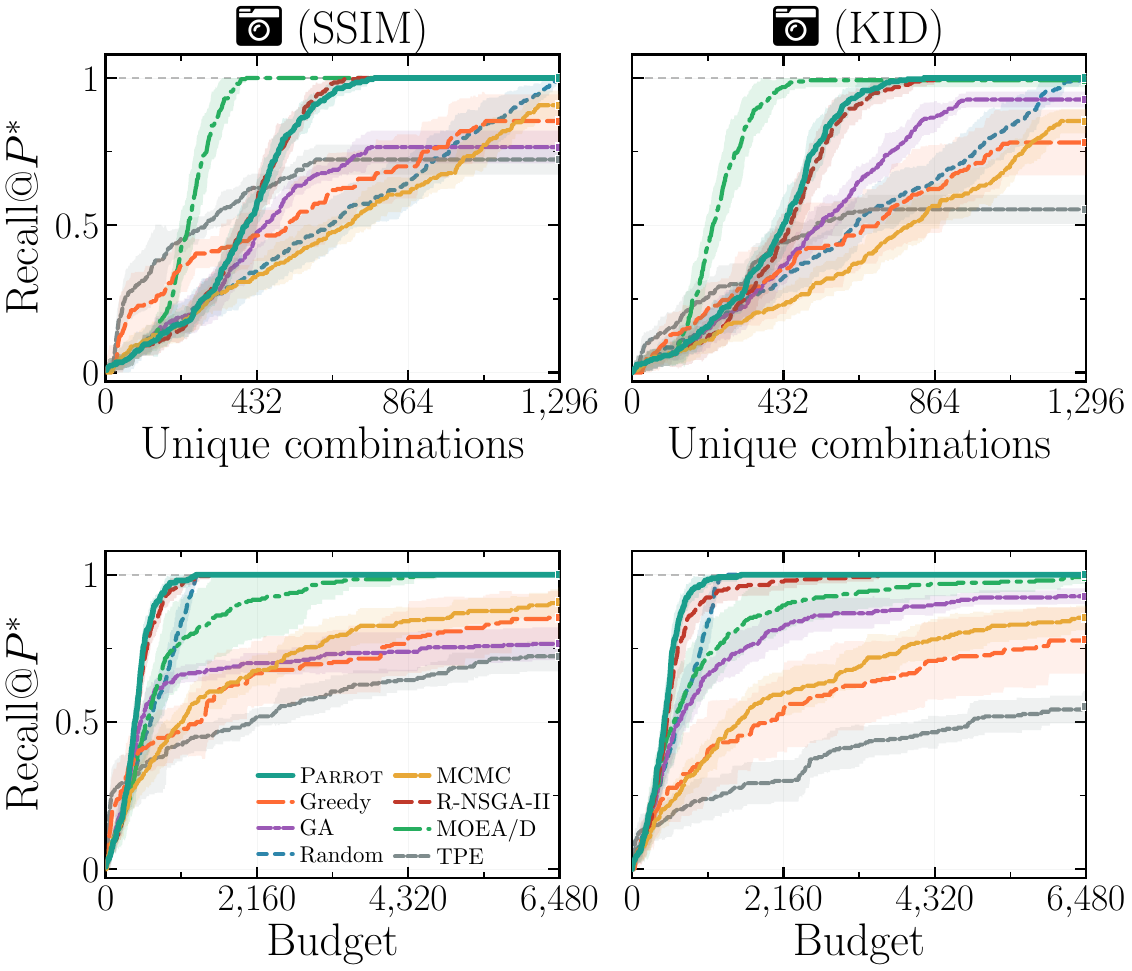}
    \hfill
    \includegraphics[width=0.49\linewidth]
    {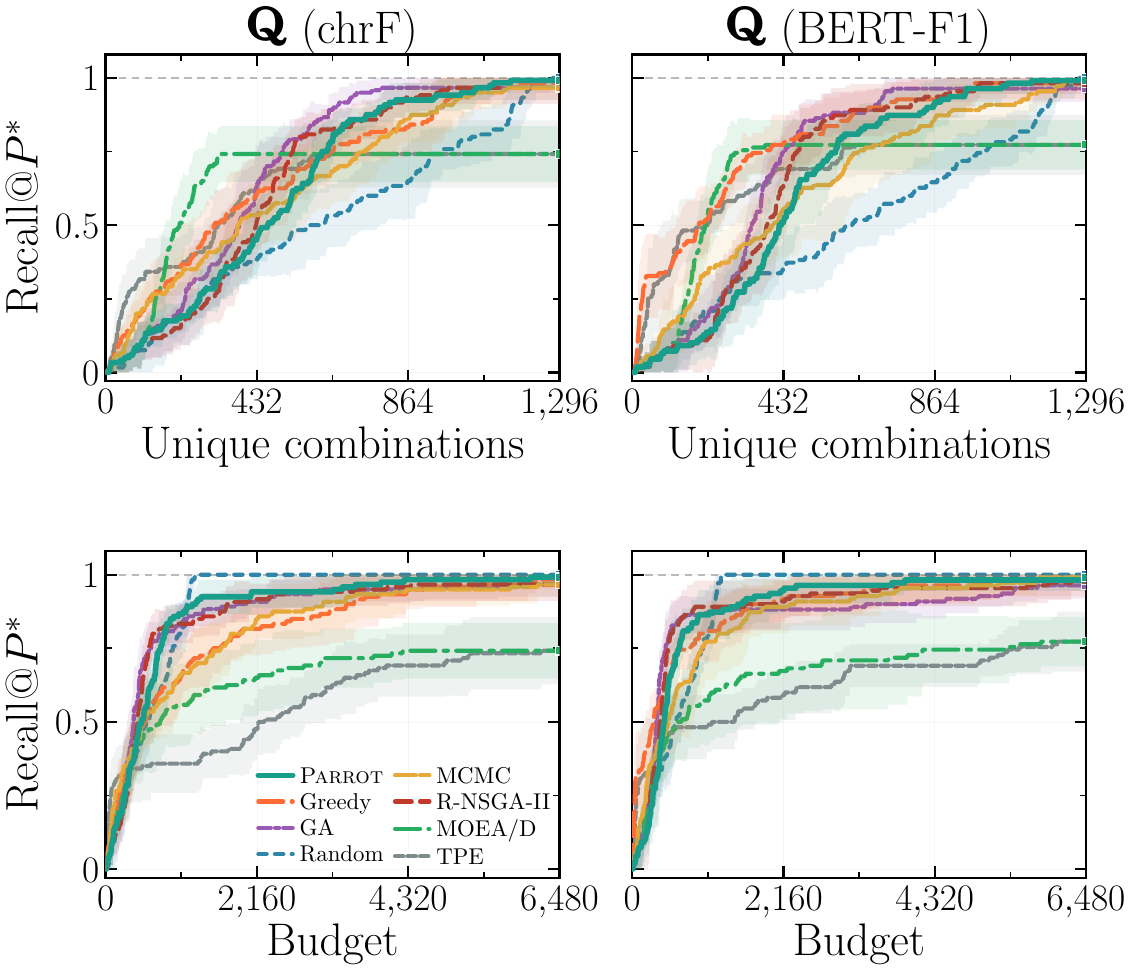}

    \par\medskip

    \includegraphics[width=0.49\linewidth]
    {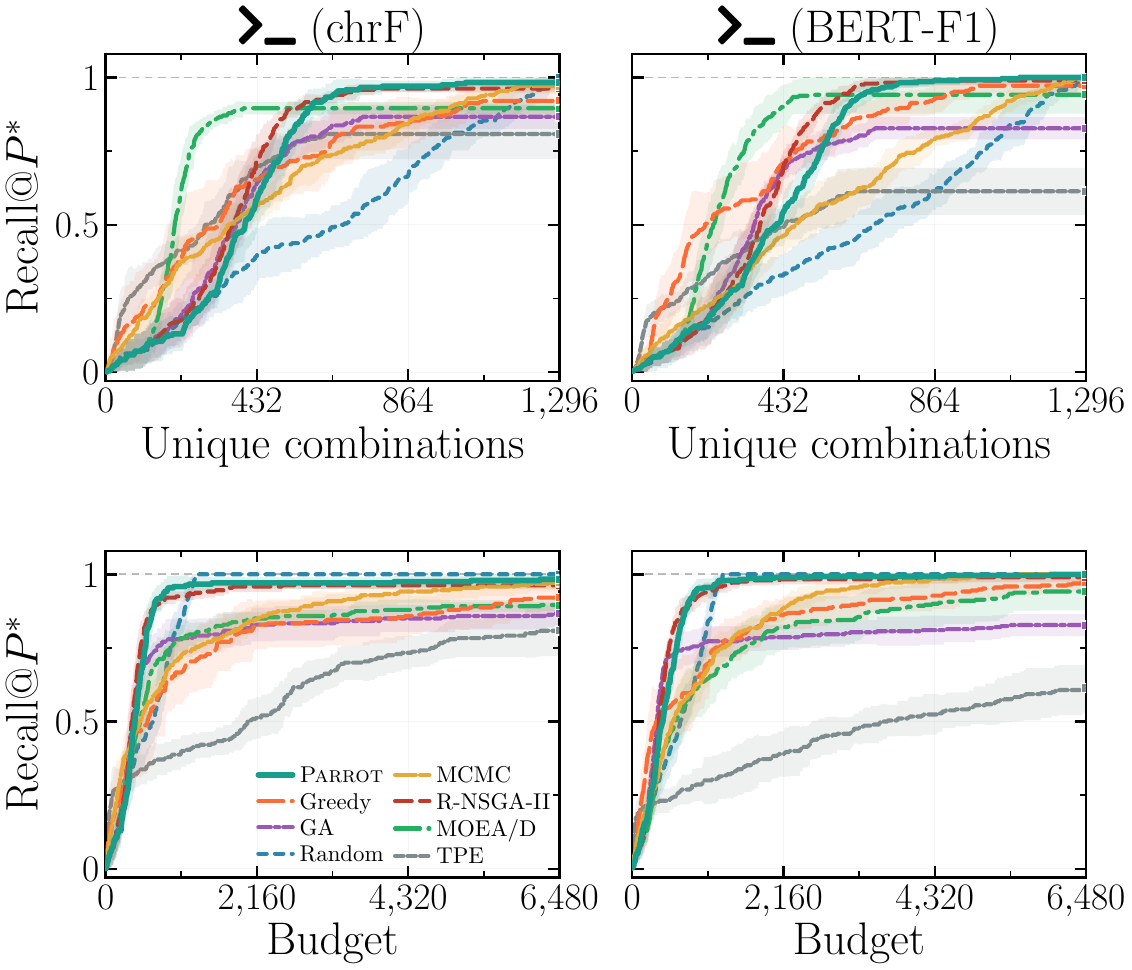}
    \hfill
    \includegraphics[width=0.49\linewidth]
    {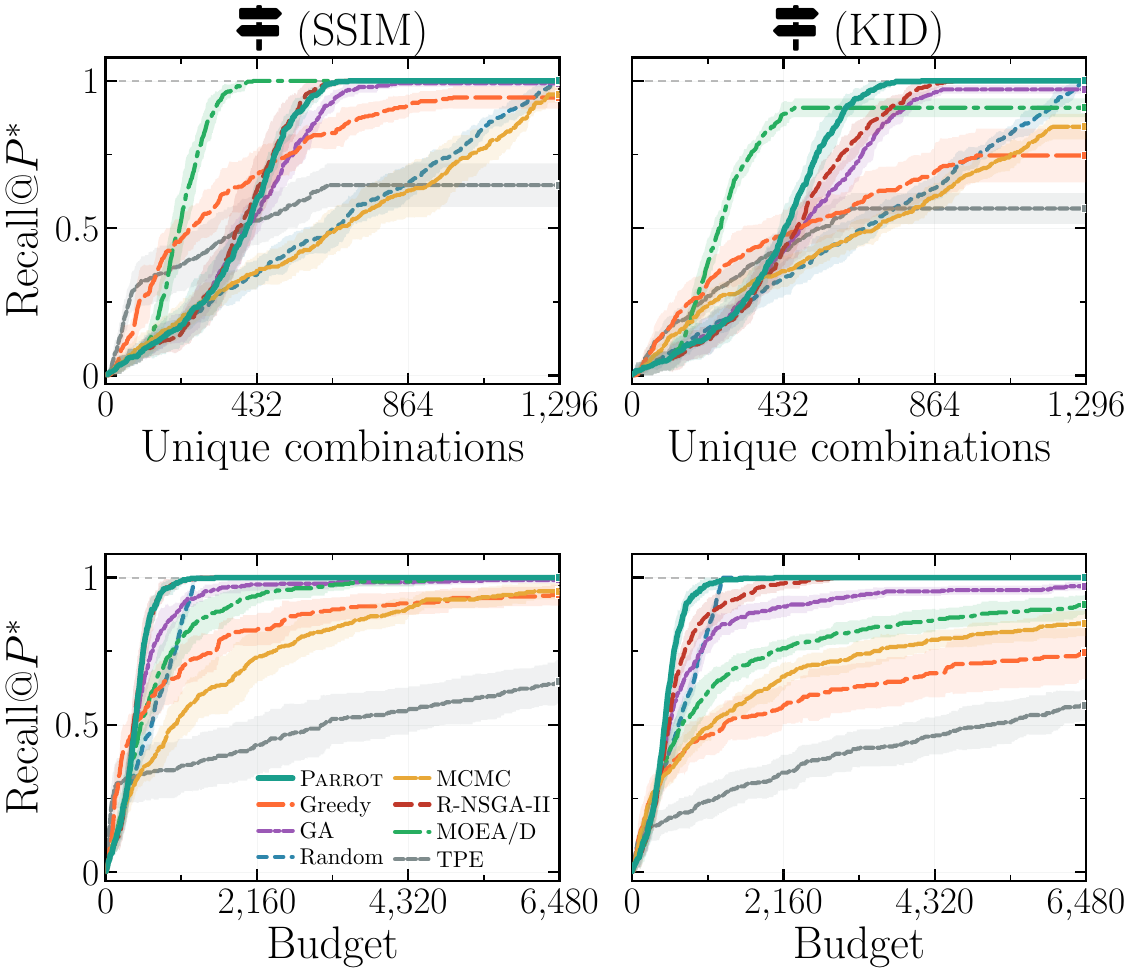}

    \caption{Recall progression across all benchmark--fidelity settings.}
    \label{fig:progression_primary}
\end{figure}

\begin{figure}[!htbp]
    \centering

    \includegraphics[width=0.49\linewidth]
    {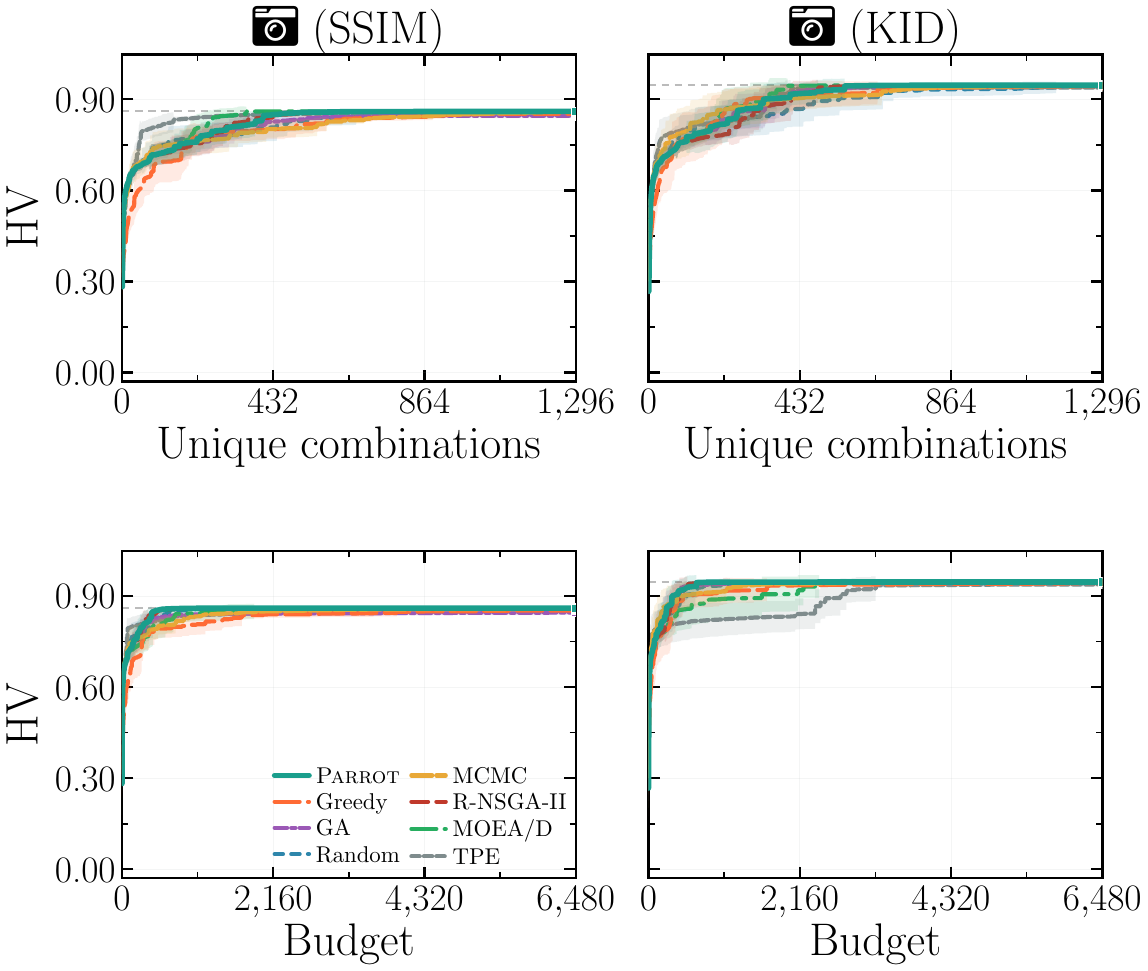}
    \hfill
    \includegraphics[width=0.49\linewidth]
    {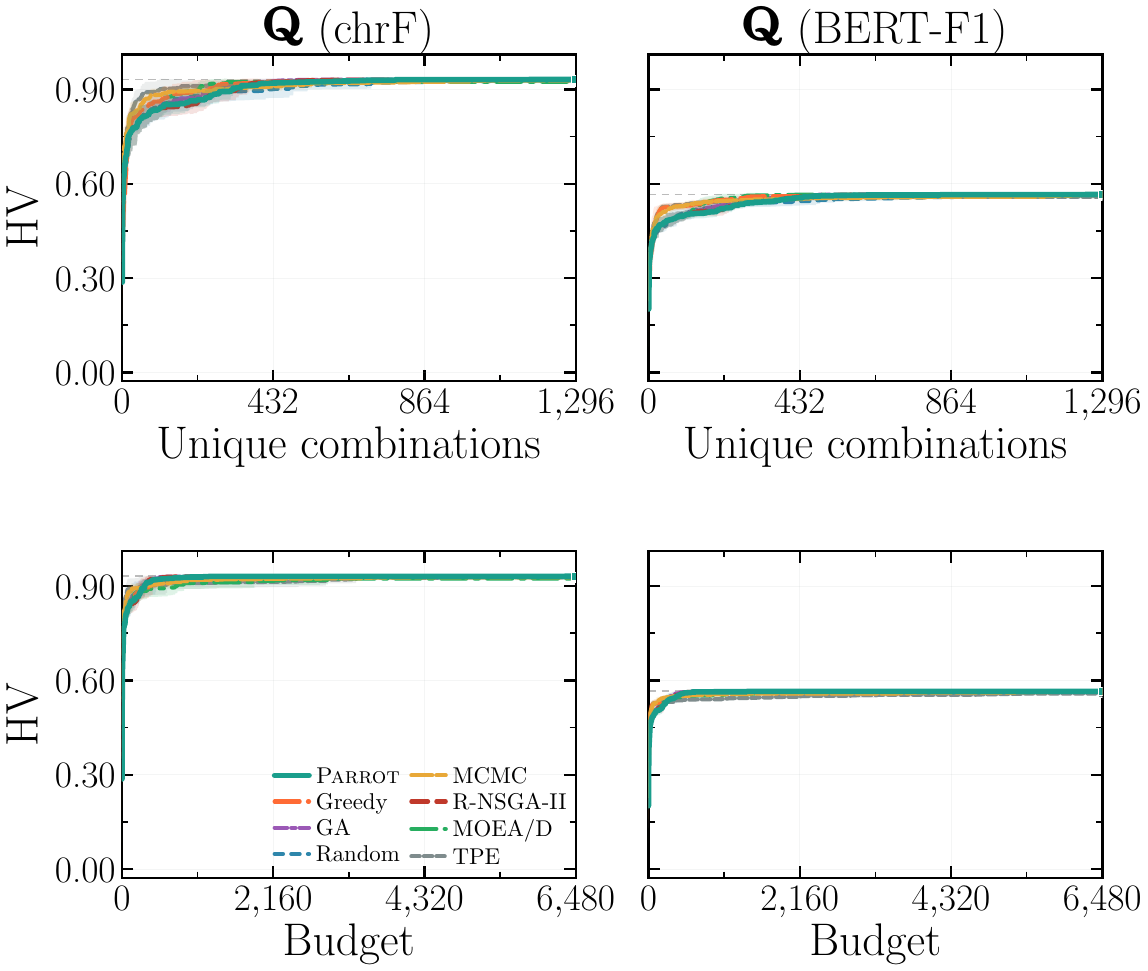}

    \par\medskip

    \includegraphics[width=0.49\linewidth]
    {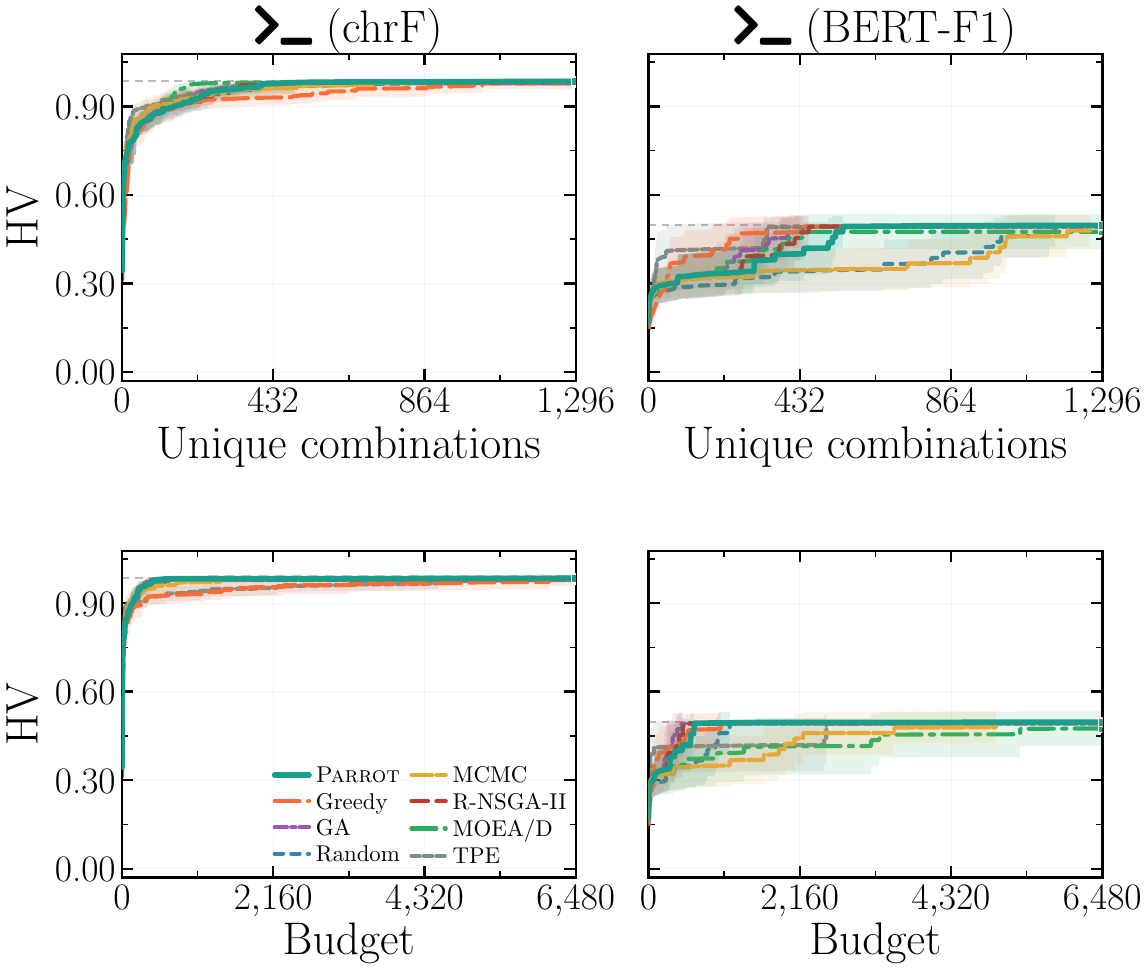}
    \hfill
    \includegraphics[width=0.49\linewidth]
    {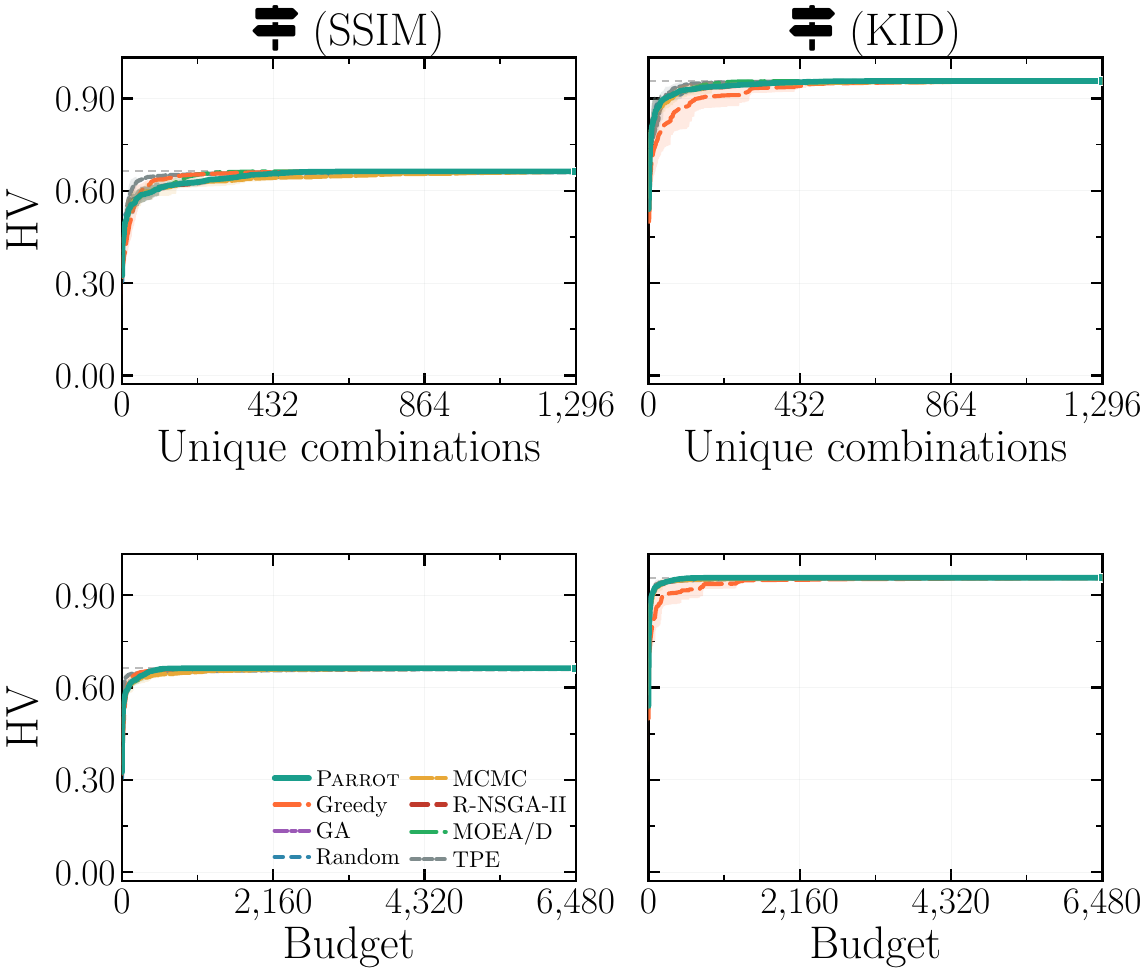}

    \caption{HV progression across all benchmark--fidelity settings.}
    \label{fig:progression_secondary}
\end{figure}

\begin{figure}[!htbp]
    \centering

    \includegraphics[width=0.49\linewidth]
    {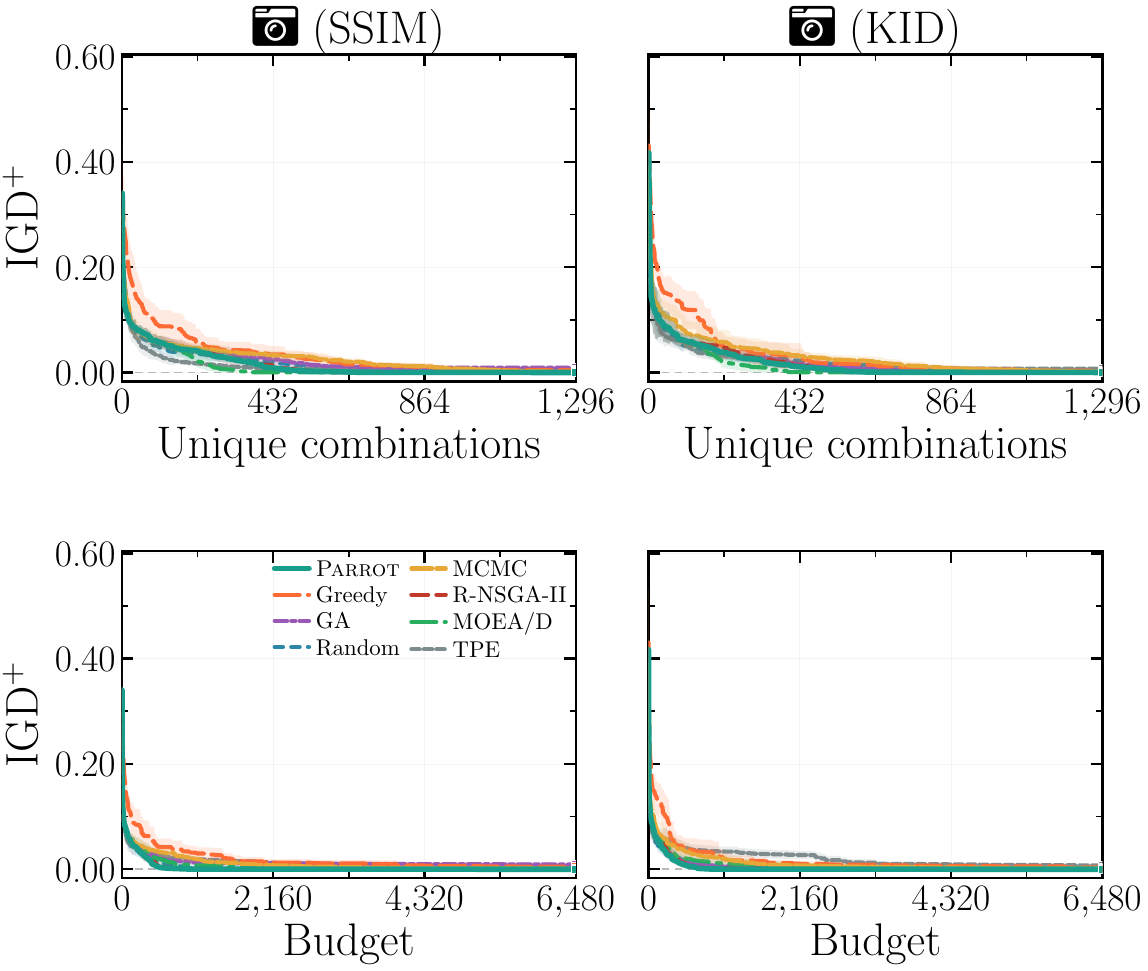}
    \hfill
    \includegraphics[width=0.49\linewidth]
    {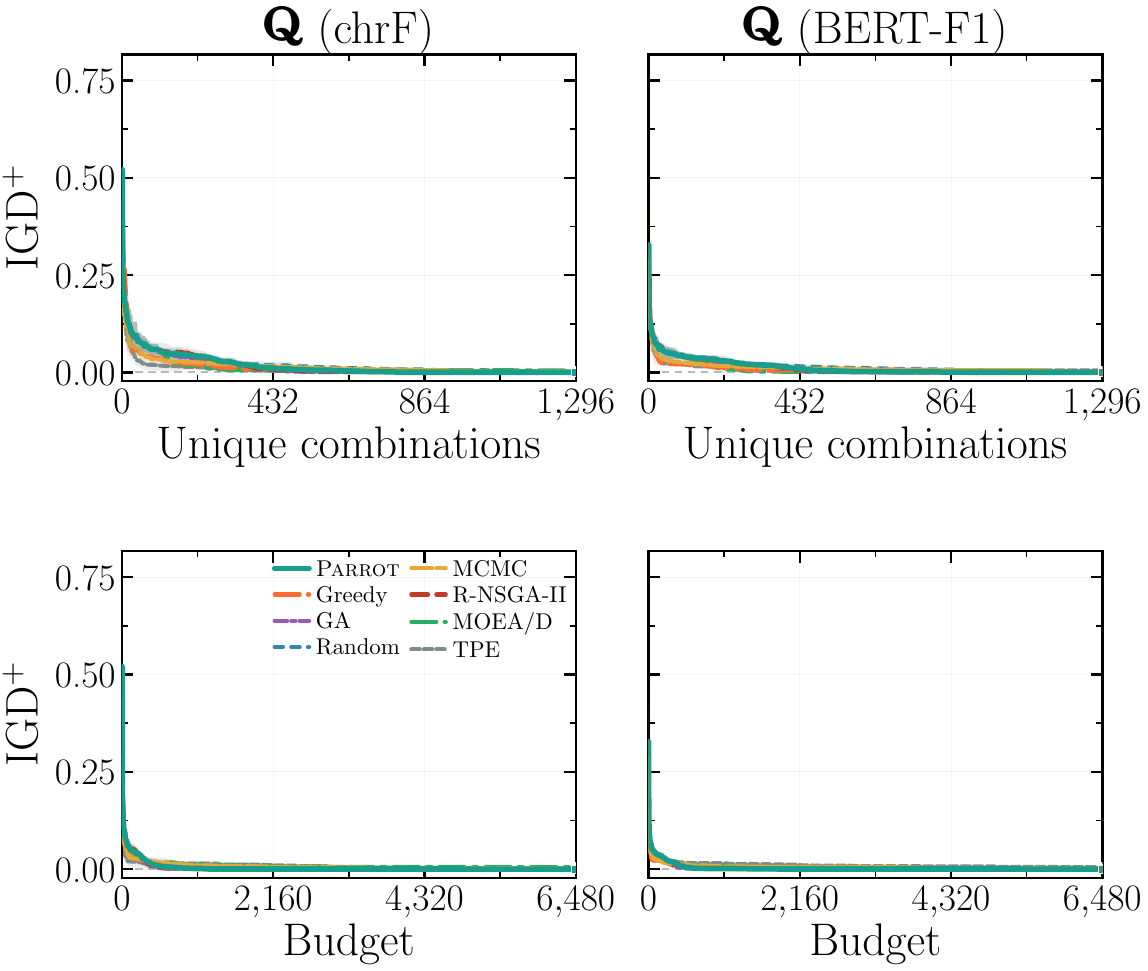}

    \par\medskip

    \includegraphics[width=0.49\linewidth]
    {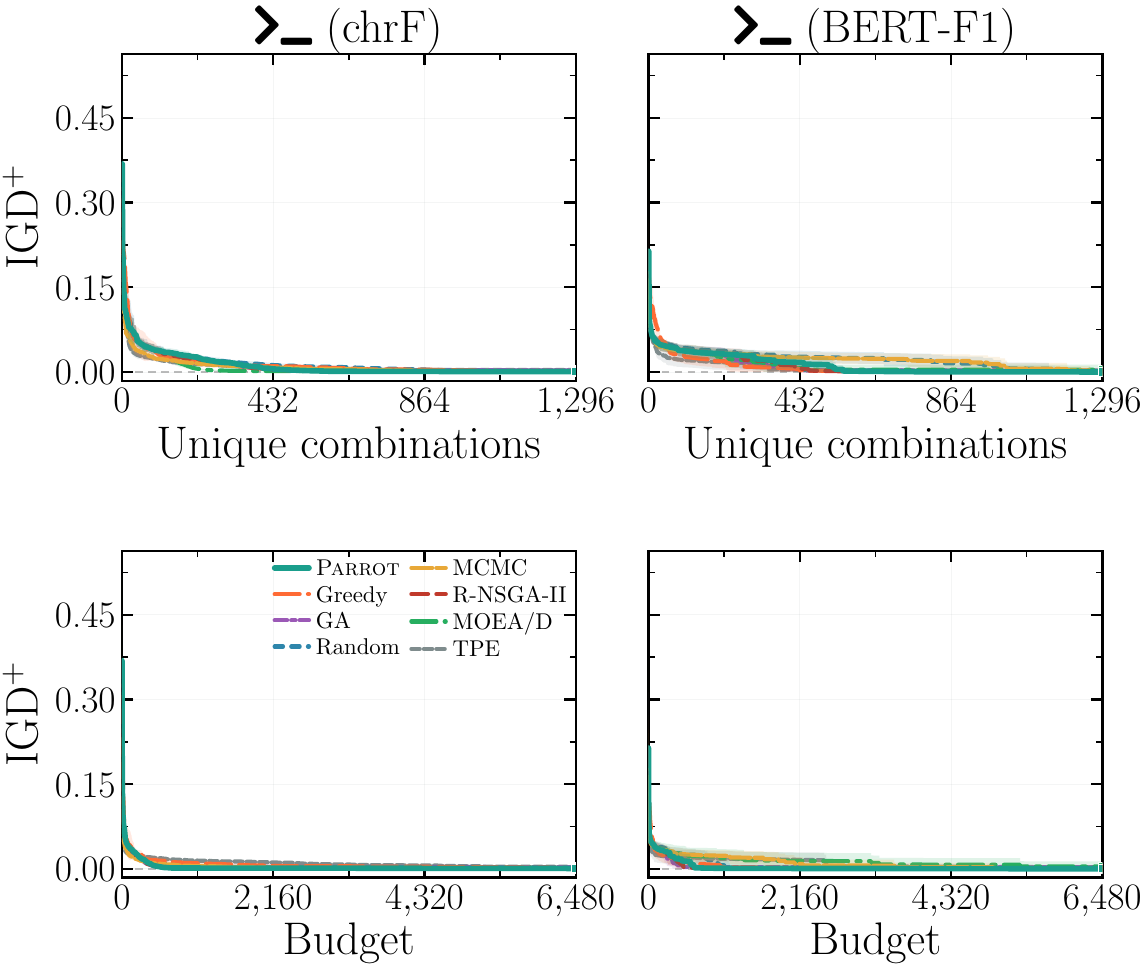}
    \hfill
    \includegraphics[width=0.49\linewidth]
    {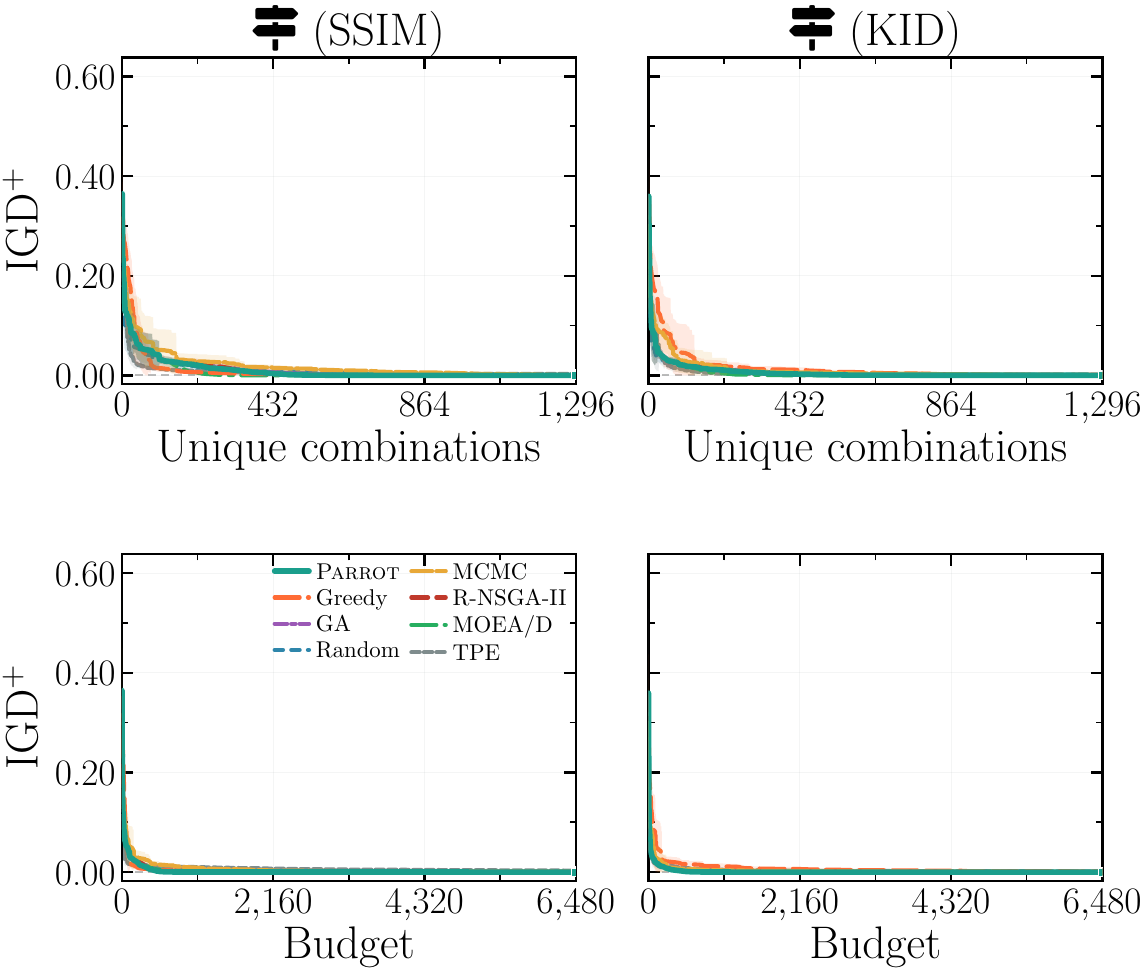}

    \caption{IGD+ progression across all benchmark--fidelity settings.}
    \label{fig:progression_igd}
\end{figure}

\paragraph{Search progression.}
Figures~\ref{fig:progression_primary},
\ref{fig:progression_secondary}, and
\ref{fig:progression_igd} show the progression of
Recall, HV, and IGD+, respectively, across all
benchmark--fidelity settings.
Within each benchmark, the top row shows progression
over distinct configuration evaluations, and the
bottom row shows progression over recorded search
proposals. The left and right columns correspond
to SSIM/chrF and KID/BERT-F1, respectively.
Lines and shaded regions denote the mean and
population standard deviation over ten seeds,
respectively. Horizontal dashed lines indicate
the corresponding reference-front indicator values.
Curves retain their final values over the remaining
evaluation horizon.
The AUC values reported in
Tables~\ref{tab:combined} and~\ref{tab:additional_metrics}
are computed over distinct configuration evaluations.

\paragraph{Additional results.}
Table~\ref{tab:additional_metrics} complements
Table~\ref{tab:combined} with results using
KID and BERT-F1.


\begin{table*}[t]
\centering
\caption{Search effectiveness and efficiency using KID and BERT-F1.}
\label{tab:additional_metrics}

\setlength{\tabcolsep}{9pt}
\renewcommand{\arraystretch}{1.1}
\resizebox{\textwidth}{!}{%
\begin{tabular}{@{}l cccc cccc cccc@{}}
\toprule

& \multicolumn{4}{c}{\textbf{AUC-Recall} $\uparrow$}
& \multicolumn{4}{c}{\textbf{AUC-HV} $\uparrow$}
& \multicolumn{4}{c}{\textbf{AUC-IGD+} $\downarrow$} \\

\cmidrule(lr){2-5}
\cmidrule(lr){6-9}
\cmidrule(lr){10-13}

Method
& \imagenetSymb & \qqpSymb & \mbppSymb & \tsignSymb
& \imagenetSymb & \qqpSymb & \mbppSymb & \tsignSymb
& \imagenetSymb & \qqpSymb & \mbppSymb & \tsignSymb \\

& KID & BERT-F1 & BERT-F1 & KID
& KID & BERT-F1 & BERT-F1 & KID
& KID & BERT-F1 & BERT-F1 & KID \\

\midrule

\textbf{\sys}
& \underline{0.69}$\pm$0.02
& 0.65$\pm$0.05
& 0.69$\pm$0.02
& \underline{0.68}$\pm$0.03
& \underline{0.90}$\pm$0.01
& \underline{0.55}$\pm$0.00
& 0.44$\pm$0.03
& \textbf{0.95}$\pm$0.00
& \underline{0.02}$\pm$0.00
& \textbf{0.01}$\pm$0.00
& \textbf{0.01}$\pm$0.00
& \underline{0.01}$\pm$0.00 \\

Greedy Search
& 0.48$\pm$0.08
& \textbf{0.79}$\pm$0.05
& \underline{0.75}$\pm$0.04
& 0.54$\pm$0.06
& 0.89$\pm$0.02
& \textbf{0.56}$\pm$0.00
& \textbf{0.47}$\pm$0.02
& 0.93$\pm$0.01
& 0.03$\pm$0.01
& \textbf{0.01}$\pm$0.00
& \textbf{0.01}$\pm$0.00
& 0.02$\pm$0.01 \\

Genetic Algorithm
& 0.57$\pm$0.03
& \underline{0.71}$\pm$0.04
& 0.63$\pm$0.02
& 0.62$\pm$0.03
& \underline{0.90}$\pm$0.01
& \underline{0.55}$\pm$0.00
& \underline{0.45}$\pm$0.02
& \textbf{0.95}$\pm$0.00
& \underline{0.02}$\pm$0.00
& \textbf{0.01}$\pm$0.00
& \textbf{0.01}$\pm$0.00
& \underline{0.01}$\pm$0.00 \\

Random Search
& 0.50$\pm$0.05
& 0.51$\pm$0.07
& 0.49$\pm$0.04
& 0.49$\pm$0.03
& 0.89$\pm$0.02
& 0.54$\pm$0.01
& 0.37$\pm$0.04
& \textbf{0.95}$\pm$0.00
& \underline{0.02}$\pm$0.00
& \underline{0.02}$\pm$0.00
& \underline{0.02}$\pm$0.01
& \underline{0.01}$\pm$0.00 \\

MCMC
& 0.41$\pm$0.03
& 0.65$\pm$0.09
& 0.59$\pm$0.03
& 0.48$\pm$0.03
& \underline{0.90}$\pm$0.02
& \underline{0.55}$\pm$0.00
& 0.37$\pm$0.05
& \underline{0.94}$\pm$0.00
& 0.03$\pm$0.01
& \textbf{0.01}$\pm$0.00
& \underline{0.02}$\pm$0.01
& \underline{0.01}$\pm$0.00 \\

R-NSGA-II
& 0.67$\pm$0.03
& 0.68$\pm$0.06
& 0.72$\pm$0.03
& 0.65$\pm$0.02
& 0.89$\pm$0.01
& \underline{0.55}$\pm$0.00
& \underline{0.45}$\pm$0.02
& \textbf{0.95}$\pm$0.00
& \underline{0.02}$\pm$0.00
& \textbf{0.01}$\pm$0.00
& \textbf{0.01}$\pm$0.00
& \underline{0.01}$\pm$0.00 \\

MOEA/D
& \textbf{0.81}$\pm$0.02
& 0.66$\pm$0.07
& \textbf{0.77}$\pm$0.04
& \textbf{0.74}$\pm$0.02
& \textbf{0.91}$\pm$0.01
& \underline{0.55}$\pm$0.00
& 0.44$\pm$0.05
& \textbf{0.95}$\pm$0.00
& \textbf{0.01}$\pm$0.00
& \textbf{0.01}$\pm$0.00
& \textbf{0.01}$\pm$0.01
& \textbf{0.00}$\pm$0.00 \\

TPE
& 0.44$\pm$0.04
& 0.66$\pm$0.07
& 0.51$\pm$0.07
& 0.45$\pm$0.05
& \underline{0.90}$\pm$0.02
& \underline{0.55}$\pm$0.00
& \textbf{0.47}$\pm$0.02
& \textbf{0.95}$\pm$0.00
& \underline{0.02}$\pm$0.00
& \textbf{0.01}$\pm$0.00
& \textbf{0.01}$\pm$0.00
& \underline{0.01}$\pm$0.00 \\

\midrule

& \multicolumn{4}{c}{\textbf{Coverage} $\uparrow$}
& \multicolumn{4}{c}{\textbf{Space} $\downarrow$}
& \multicolumn{4}{c}{\textbf{Budget} $\downarrow$} \\

\cmidrule(lr){2-5}
\cmidrule(lr){6-9}
\cmidrule(lr){10-13}

Method
& \imagenetSymb & \qqpSymb & \mbppSymb & \tsignSymb
& \imagenetSymb & \qqpSymb & \mbppSymb & \tsignSymb
& \imagenetSymb & \qqpSymb & \mbppSymb & \tsignSymb \\

& KID & BERT-F1 & BERT-F1 & KID
& KID & BERT-F1 & BERT-F1 & KID
& KID & BERT-F1 & BERT-F1 & KID \\

\midrule

\textbf{\sys}
& \textbf{1.00}$\pm$0.00
& \underline{0.99}$\pm$0.03
& \textbf{1.00}$\pm$0.00
& \textbf{1.00}$\pm$0.00
& \underline{0.55}$\pm$0.05
& 0.72$\pm$0.14
& \textbf{0.64}$\pm$0.12
& \textbf{0.55}$\pm$0.04
& \textbf{0.17}$\pm$0.04
& \underline{0.43}$\pm$0.31
& \underline{0.34}$\pm$0.25
& \textbf{0.19}$\pm$0.05 \\

Greedy Search
& 0.78$\pm$0.11
& 0.98$\pm$0.05
& 0.97$\pm$0.03
& 0.75$\pm$0.09
& 1.00$\pm$0.00
& \textbf{0.65}$\pm$0.19
& 0.88$\pm$0.15
& 1.00$\pm$0.00
& 1.00$\pm$0.00
& 0.50$\pm$0.27
& 0.90$\pm$0.15
& 1.00$\pm$0.00 \\

Genetic Algorithm
& 0.93$\pm$0.03
& 0.96$\pm$0.04
& 0.83$\pm$0.04
& \underline{0.97}$\pm$0.01
& 1.00$\pm$0.00
& 0.70$\pm$0.25
& 1.00$\pm$0.00
& 0.97$\pm$0.10
& 1.00$\pm$0.00
& 0.76$\pm$0.33
& 1.00$\pm$0.00
& 1.00$\pm$0.01 \\

Random Search
& \textbf{1.00}$\pm$0.00
& \textbf{1.00}$\pm$0.00
& \textbf{1.00}$\pm$0.00
& \textbf{1.00}$\pm$0.00
& 0.93$\pm$0.05
& 0.93$\pm$0.04
& 0.95$\pm$0.06
& 0.98$\pm$0.02
& \underline{0.19}$\pm$0.01
& \textbf{0.19}$\pm$0.01
& \textbf{0.19}$\pm$0.01
& \underline{0.20}$\pm$0.00 \\

MCMC
& 0.85$\pm$0.04
& \underline{0.99}$\pm$0.03
& \textbf{1.00}$\pm$0.00
& 0.84$\pm$0.04
& 1.00$\pm$0.00
& 0.84$\pm$0.17
& 0.94$\pm$0.04
& 1.00$\pm$0.00
& 1.00$\pm$0.00
& 0.62$\pm$0.28
& 0.64$\pm$0.14
& 1.00$\pm$0.00 \\

R-NSGA-II
& \textbf{1.00}$\pm$0.00
& 0.98$\pm$0.04
& \underline{0.99}$\pm$0.02
& \textbf{1.00}$\pm$0.00
& 0.59$\pm$0.06
& \underline{0.68}$\pm$0.21
& \underline{0.68}$\pm$0.22
& \underline{0.65}$\pm$0.03
& 0.32$\pm$0.15
& 0.55$\pm$0.36
& 0.55$\pm$0.34
& 0.35$\pm$0.06 \\

MOEA/D
& \underline{0.99}$\pm$0.02
& 0.77$\pm$0.08
& 0.94$\pm$0.06
& 0.91$\pm$0.03
& \textbf{0.38}$\pm$0.21
& 1.00$\pm$0.00
& 0.81$\pm$0.29
& 1.00$\pm$0.00
& 0.63$\pm$0.27
& 1.00$\pm$0.00
& 0.94$\pm$0.10
& 1.00$\pm$0.00 \\

TPE
& 0.55$\pm$0.05
& 0.77$\pm$0.10
& 0.61$\pm$0.08
& 0.57$\pm$0.05
& 1.00$\pm$0.00
& 1.00$\pm$0.00
& 1.00$\pm$0.00
& 1.00$\pm$0.00
& 1.00$\pm$0.00
& 1.00$\pm$0.00
& 1.00$\pm$0.00
& 1.00$\pm$0.00 \\

\bottomrule
\end{tabular}%
}
\end{table*}

\begin{figure}[!htbp]
\centering
\setlength{\tabcolsep}{0pt}
\resizebox{0.99\textwidth}{!}{%
\begin{tabular}{cccc}

\includegraphics[width=0.1820\textwidth]{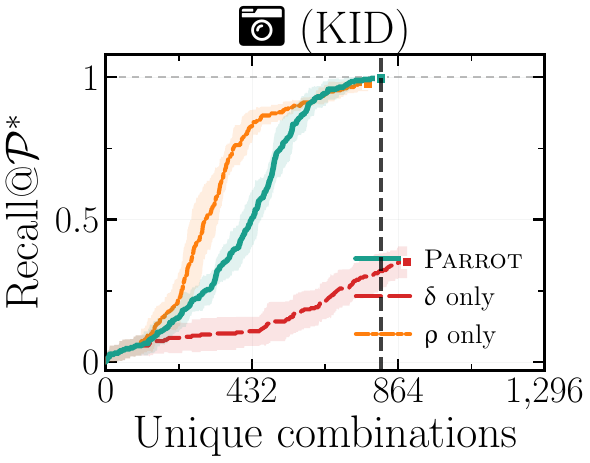} &
\includegraphics[width=0.1650\textwidth]{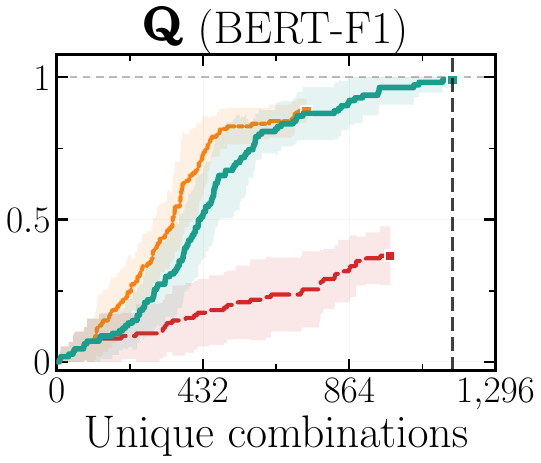} &
\includegraphics[width=0.1650\textwidth]{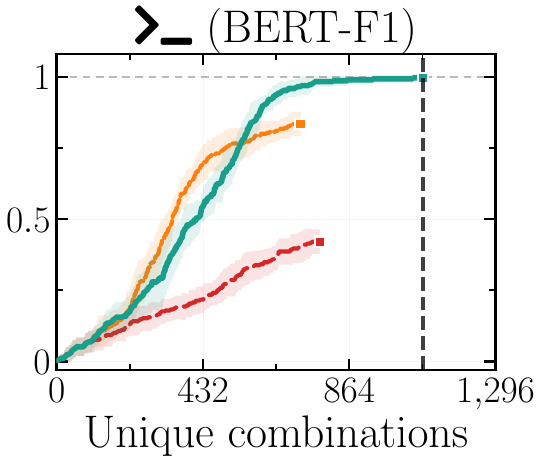} &
\includegraphics[width=0.1650\textwidth]{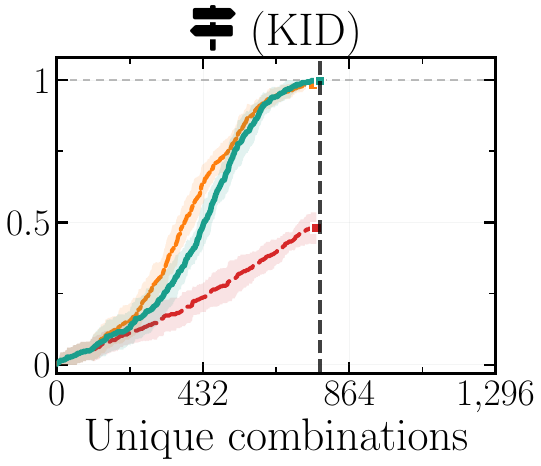} \\

\end{tabular}}
\caption{Bi-objective vs.\ single-objective search.}
\label{fig:ablation-kid}
\end{figure}

\section{Additional Objective Ablation}\label{app:single}
Figure~\ref{fig:ablation-kid} complements the
main-paper SSIM/chrF results.
Although GA and NSGA-II differ in their selection
mechanisms, optimising $\updelta$ or $\uprho$ alone
favours one objective rather than exploring
trade-offs between both objectives.

\section{Additional Structural Query Results}\label{app:queries}
The KID/BERT-F1 panel complements Figure~\ref{fig:structural-all}. The main paper reports the combined recovery statistics and distinguishes reuse from runtime savings. Local fronts include non-clean configurations with zero degradation.
\begin{figure}[!htbp]
\centering
\resizebox{1.0\textwidth}{!}{\includegraphics{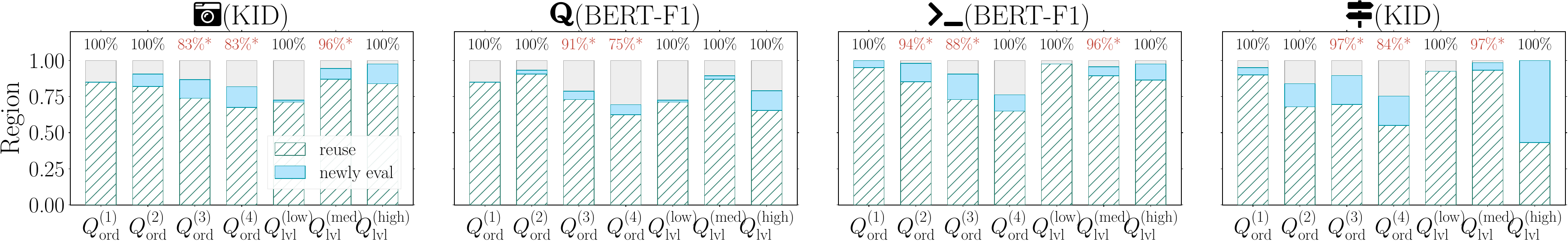}}
\caption{Evaluation reuse and local-front recovery.}
\label{fig:structural-secondary}
\end{figure}

\clearpage
\section{Local Pareto Front Geometry}
\label{app:local_geometry}

Figures~\ref{fig:queries-imagenet-ssim} and
\ref{fig:queries-imagenet-kid} illustrate the exact local
Pareto fronts for {\imagenetSymb} under SSIM and KID,
respectively, complementing Table~\ref{tab:query_summary}.
The top row presents the four perturbation-order queries,
while the bottom row presents the low-, medium-, and
high-severity queries.
The subplot annotations $\mathcal{P}_{\mathrm{loc}}^*$,
\texttt{overlap}, and \texttt{new} correspond to
$\mathcal{P}_Q^*$, \texttt{ovl} (teal), and
\texttt{local} (orange) in Table~\ref{tab:query_summary},
respectively.
The term \texttt{new} denotes configurations on the local
Pareto front but not on the global Pareto front, rather
than newly evaluated configurations.
These examples illustrate how the local trade-offs and
their overlap with the global Pareto front vary across
query regions and fidelity metrics.

\newcommand{\querypanel}[2]{%
  \IfFileExists{queries/fig_imagenet_#1_Q_#2.pdf}{%
    \includegraphics[width=0.235\linewidth]
    {queries/fig_imagenet_#1_Q_#2.pdf}%
  }{\fbox{\parbox[c][25mm][c]{0.21\linewidth}
    {\centering\scriptsize Missing plot\\
    \texttt{\detokenize{#1/#2}}}}}%
}

\begin{figure}[H]
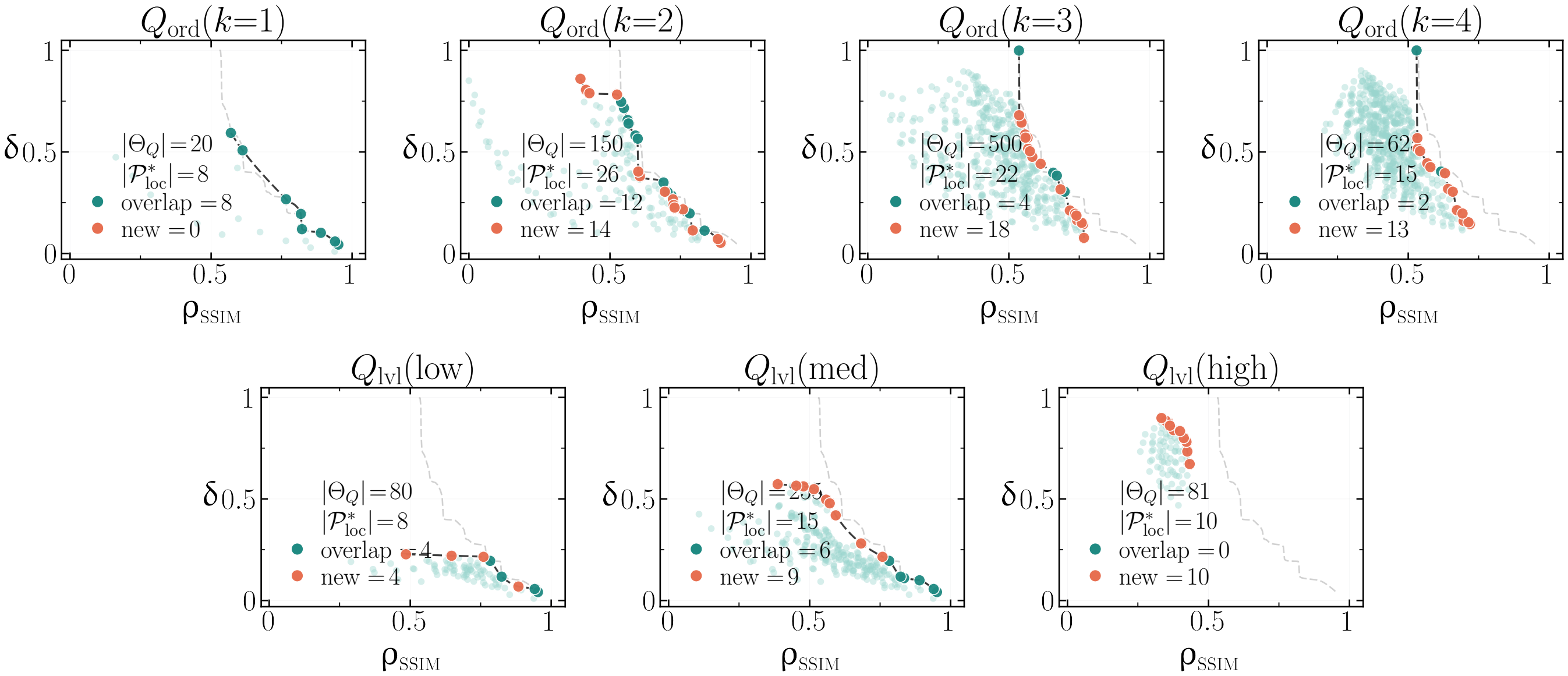

\centering
\querypanel{ssim_chrf}{ord_1}\hfill
\querypanel{ssim_chrf}{ord_2}\hfill
\querypanel{ssim_chrf}{ord_3}\hfill
\querypanel{ssim_chrf}{ord_4}
\par\medskip
\querypanel{ssim_chrf}{lvl_low}\hspace{0.015\linewidth}
\querypanel{ssim_chrf}{lvl_med}\hspace{0.015\linewidth}
\querypanel{ssim_chrf}{lvl_high}
\caption{Exact local Pareto fronts for {\imagenetSymb} (SSIM).}
\label{fig:queries-imagenet-ssim}
\end{figure}

\begin{figure}[H]
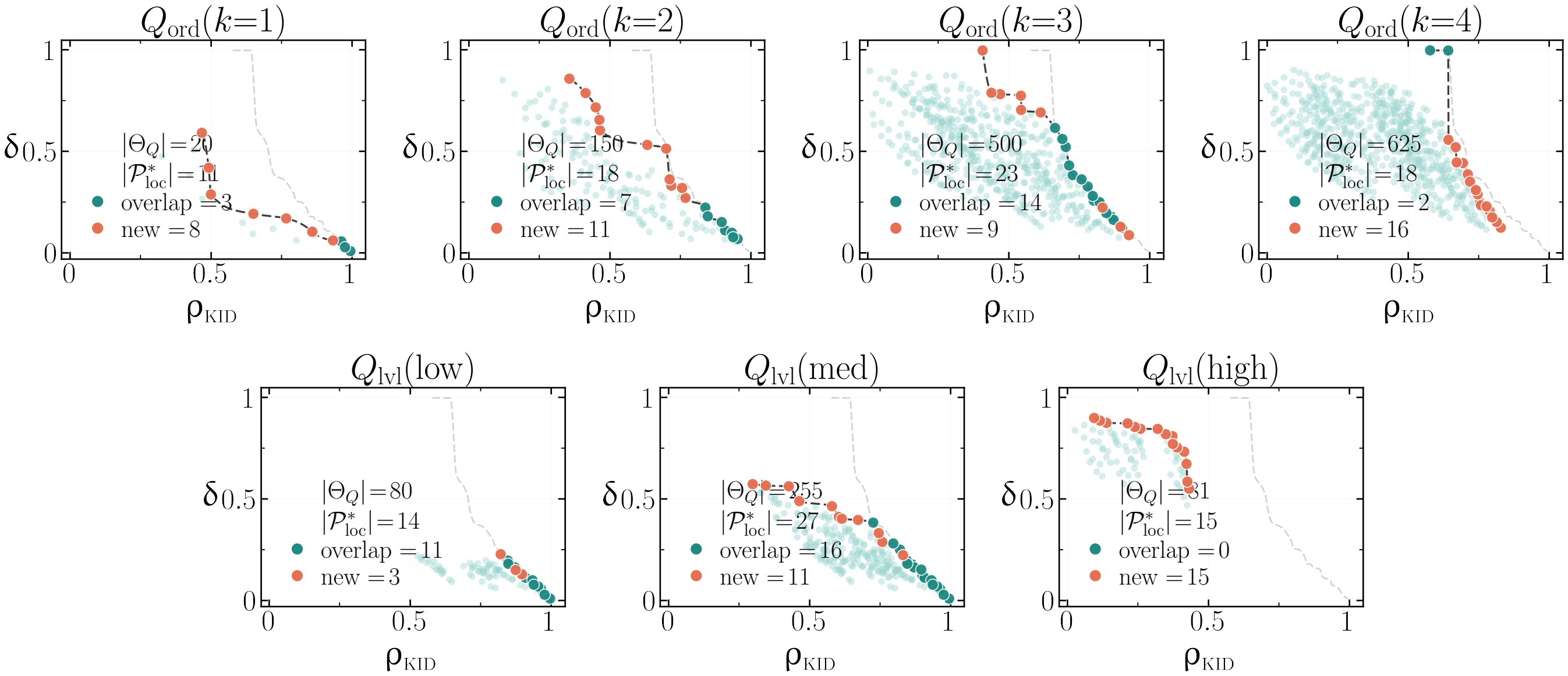

\centering
\querypanel{kid_bert}{ord_1}\hfill
\querypanel{kid_bert}{ord_2}\hfill
\querypanel{kid_bert}{ord_3}\hfill
\querypanel{kid_bert}{ord_4}
\par\medskip
\querypanel{kid_bert}{lvl_low}\hspace{0.015\linewidth}
\querypanel{kid_bert}{lvl_med}\hspace{0.015\linewidth}
\querypanel{kid_bert}{lvl_high}
\caption{Exact local Pareto fronts for {\imagenetSymb} (KID).}
\label{fig:queries-imagenet-kid}
\end{figure}

\end{document}